\pdfoutput=1
\documentclass[conference]{IEEEtran}
\IEEEoverridecommandlockouts
\usepackage[T1]{fontenc}
\usepackage{silence}
\usepackage[dvipsnames]{xcolor}
\usepackage{graphicx}
\usepackage{amsmath}
\usepackage{amssymb}
\usepackage{booktabs}
\usepackage{xspace}
\usepackage[hyphens]{url}
\usepackage[numbers,sort&compress]{natbib}
\usepackage[format=plain,labelformat=simple,labelsep=period,font=small,compatibility=false]{caption}
\usepackage[font=footnotesize,skip=3pt,subrefformat=parens]{subcaption}
\usepackage[shortlabels,inline]{enumitem}
\setlist[itemize]{itemsep=1pt,parsep=0pt,leftmargin=*,topsep=1pt}
\setlist[enumerate]{itemsep=1pt,parsep=0pt,leftmargin=*,topsep=1pt}
\usepackage{algorithm}
\usepackage{algpseudocode}
\usepackage{placeins}
\usepackage[expansion=false]{microtype}
\usepackage[skins]{tcolorbox}
\usepackage{needspace}

\AtBeginDocument{%
  \setlength{\abovedisplayskip}{7.5pt plus 2pt minus 2pt}%
  \setlength{\belowdisplayskip}{7.5pt plus 2pt minus 2pt}%
  \setlength{\abovedisplayshortskip}{3.5pt plus 1.5pt}%
  \setlength{\belowdisplayshortskip}{5.5pt plus 1.5pt minus 1pt}%
}
\definecolor{costateal}{HTML}{607B91}
\definecolor{takebg}{HTML}{F1F5F6}
\newtcolorbox{questionbox}{
  enhanced,
  colback=white,colframe=costateal,
  boxrule=0.5pt,arc=1.3pt,
  left=4.5pt,right=4.5pt,top=3pt,bottom=3pt,boxsep=0pt,
  before skip=3.5pt,after skip=3.5pt,
  fontupper=\small
}
\newtcolorbox{keytakeaway}{
  enhanced,
  colback=takebg,frame hidden,
  borderline west={1.2pt}{0pt}{costateal},
  sharp corners,
  left=5.5pt,right=4.5pt,top=3pt,bottom=3pt,boxsep=0pt,
  before skip=3.5pt,after skip=3.5pt,
  fontupper=\small
}

\newcommand{\E}{\mathbb{E}}
\newcommand{\sg}{\operatorname{sg}}
\newcommand{\KL}{D_{\mathrm{KL}}}
\newcommand{\missing}{\textemdash}

\definecolor{ieeeBlue}{rgb}{0.15,0.38,0.65}
\usepackage[
  breaklinks,
  colorlinks,
  allcolors=ieeeBlue,
  pdftitle={RoboMOPD: Interaction-Efficient Multi-Teacher On-Policy Distillation for Flow-Based Vision-Language-Action Models},
  pdfauthor={Xinyu Zhou, Jie Peng, Yifan Li, Bo Yan, Song Wang, Yu Kong, Xiaobo Tan, Tianlong Chen}
]{hyperref}
\usepackage[capitalize]{cleveref}
\crefname{section}{Sec.}{Secs.}
\Crefname{section}{Section}{Sections}
\Crefname{table}{Table}{Tables}
\crefname{table}{Tab.}{Tabs.}

\makeatletter
\DeclareRobustCommand\onedot{\futurelet\@let@token\@onedot}
\def\@onedot{\ifx\@let@token.\else.\null\fi\xspace}

\makeatother

\title{RoboMOPD: Interaction-Efficient Multi-Teacher On-Policy Distillation\\for Flow-Based Vision-Language-Action Models}
\author{%
  \IEEEauthorblockN{%
    Xinyu Zhou\textsuperscript{1,*,\textdagger}\thanks{%
      \makebox[0.75em][l]{\textsuperscript{*}}These authors contributed equally.\newline
      \hspace*{1em}\makebox[0.75em][l]{\textsuperscript{\textdagger}}Corresponding author: Xinyu Zhou (\texttt{zhouxi63@msu.edu}).%
    },
    Jie Peng\textsuperscript{2,*},
    Yifan Li\textsuperscript{1,*},
    Bo Yan\textsuperscript{3},
    Song Wang\textsuperscript{3},
    Yu Kong\textsuperscript{1},
    Xiaobo Tan\textsuperscript{1},
    Tianlong Chen\textsuperscript{4}%
  }\\[6pt]
  \IEEEauthorblockA{%
    \textsuperscript{1}Michigan State University \qquad
    \textsuperscript{2}Foci Labs \\
    \textsuperscript{3}University of Central Florida \qquad
    \textsuperscript{4}University of North Carolina at Chapel Hill%
  }%
}

\newenvironment{supplementpanel}[1][12pt]{%
  \def\supplementpanelgap{#1}%
  \par\noindent\begin{minipage}{\linewidth}\centering\captionsetup{type=figure,skip=6pt}%
}{\end{minipage}\par\addvspace{\supplementpanelgap}}
\begin{document}
\maketitle
\bstctlcite{bib:no-url}
\thispagestyle{plain}
\pagestyle{plain}
\begin{abstract}
Task-specific post-training yields specialized vision-language-action (VLA) models whose capabilities remain fragmented across separate checkpoints.
We formulate consolidating them into one shared policy as multi-teacher on-policy distillation (MOPD) under a tight, shared environment interaction budget, querying specialists along closed-loop student rollouts while jointly targeting average success and worst-case specialist shortfalls.
However, costly robot rollouts limit trajectories---and thus supervision---per round, while uneven task progress leaves lagging groups behind under uniform budgets.
We propose RoboMOPD, an interaction-efficient framework for flow-based VLAs that pairs task-routed analytic-KL flow distillation with two complementary mechanisms.
Exploiting the decoupling between environment interaction and conditional flow generation, \emph{rollout reuse} performs multiple student updates per round on retained observations while refreshing flow states and teacher targets.
\emph{Rollout allocation} calibrates progress against each specialist, redirecting rollout quotas and synchronized training query shares toward lagging groups at a fixed budget.
On RoboTwin 2.0 and LIBERO---consolidating $\pi_{0.5}$ SFT and GR00T RL specialists---at matched trajectory budgets, RoboMOPD improves interval-averaged success over standard MOPD by 15.8 and 6.2 percentage points, respectively, while reducing the average maximum teacher-student gap by roughly 40\%, with component analyses isolating each mechanism's role.
\textbf{Project page:}~\href{https://zh-xinyu.github.io/robomopd-page}{\normalfont\ttfamily\footnotesize\normalcolor https://\allowbreak zh-xinyu.github.io/\allowbreak\mbox{robomopd-page}}
\end{abstract}
\section{Introduction}
\label{sec:intro}
\begin{figure}[t]
  \centering
  \includegraphics[width=\linewidth]{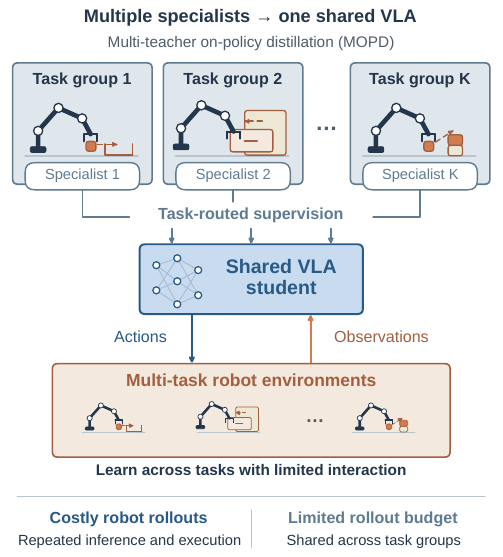}
  \caption{\textbf{Multi-task specialist consolidation with limited robot interaction.} Separately post-trained specialists provide supervision for one shared VLA across their task groups; only the student is deployed. Robot rollouts require repeated policy inference and environment execution, and task groups share a limited rollout budget. The illustrated operations are schematic examples.}
  \label{fig:motivation}
\end{figure}
Vision-language-action (VLA) models provide a common policy architecture for diverse robotic manipulation tasks~\cite{kim2024openvla,black2024pi0,pi2025pi05,nvidia2025groot}.
Achieving high task reliability, however, typically requires task-specific post-training via supervised fine-tuning (SFT) or reinforcement learning (RL), leaving specialized capabilities fragmented across separate checkpoints~\cite{kim2024openvla,zang2026rlinfvla}.
Deploying these capabilities across tasks requires maintaining multiple models and selecting the appropriate specialist at test time.
We therefore study how to consolidate these independently post-trained specialists into a single shared VLA policy over their target tasks (\cref{fig:motivation}).

Policy distillation offers a natural way to transfer specialist behaviors into a shared student~\cite{rusu2015policy,xu2025rldg}.
In closed-loop robot control, however, the student's actions govern its subsequent observations, creating a state-distribution mismatch relative to teacher trajectories~\cite{ross2011dagger}.
On-policy distillation (OPD) resolves this mismatch by querying teacher supervision directly on student-visited observations~\cite{zhong2026vlaopd}.
Yet collecting closed-loop robot rollouts is expensive because it repeatedly interleaves VLA inference with environment execution and physical or simulator resets~\cite{luo2024serl,zang2026rlinfvla}, forcing multi-task learning to operate under a tight, shared interaction budget.
To our knowledge, we are the first to formulate multi-task VLA specialist consolidation as multi-teacher on-policy distillation (MOPD) under a limited, shared environment interaction budget: the shared student executes tasks across all groups while each group's frozen specialist supplies task-routed supervision, aiming to improve overall success while reducing the largest remaining shortfalls from the specialists.

Tackling this MOPD formulation in robotics raises two challenges.
First, costly rollouts limit the number of trajectories collected per round, constraining how much can be learned from collected experience.
Second, task groups vary in difficulty and learning progress~\cite{portelas2020alpgmm}, so dividing a scarce budget uniformly leaves lagging groups far behind their specialists.
Addressing the first challenge exploits a structural property of flow-based VLAs~\cite{black2024pi0,pi2025pi05,nvidia2025groot}: environment interaction, which transitions observations across steps, is decoupled from conditional action generation, which integrates a velocity field from noise into an action chunk given a fixed observation.
Once an observation is collected, an updated student can therefore regenerate fresh conditional flow trajectories and receive updated teacher supervision without another environment rollout.

\begin{figure*}[t]
  \centering
  \includegraphics[width=\textwidth]{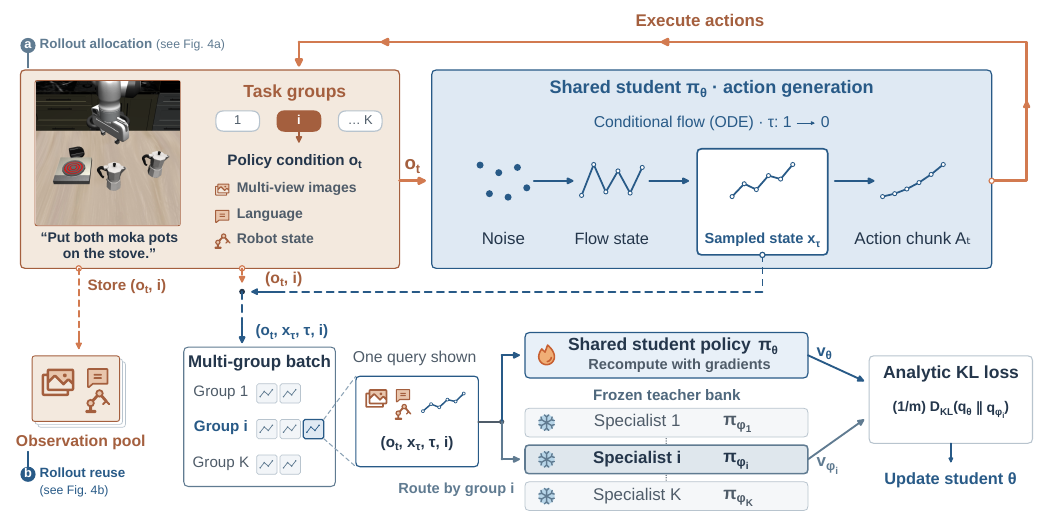}
  \caption{\textbf{Robotic MOPD: student interaction and routed supervision.} \emph{Top:} the student generates action chunks through a conditional ODE and executes an action prefix to collect observations. \emph{Bottom:} each query $(o_t,x_\tau,\tau,i)$ is routed to specialist $i$; the analytic KL loss compares auxiliary Gaussian transitions defined by their velocity predictions. Markers (a) and (b) link to allocation and reuse in \cref{fig:efficiency}. The scene is a LIBERO-Long demonstration observation; query counts and action sequences are schematic.}
  \label{fig:overview}
\end{figure*}

We introduce \textbf{RoboMOPD}, an interaction-efficient MOPD framework for flow-based VLAs (\cref{fig:overview}).
RoboMOPD realizes task-routed on-policy distillation across coupled environment interaction and conditional flow generation: the student executes actions in a closed loop to collect observations, while states sampled along its conditional flow trajectories are routed to the corresponding frozen specialist to minimize an analytic KL loss between auxiliary Gaussian transitions.
To improve interaction efficiency, RoboMOPD integrates two complementary mechanisms.
First, to extract more learning from each collected trajectory, \emph{rollout reuse} decouples observation collection from flow supervision: it retains collected observations across multiple student updates per round while regenerating conditional flow states and refreshing teacher targets under the evolving student.
Second, to keep lagging task groups from stalling, \emph{rollout allocation} uses each frozen specialist's success rate as a calibrated reference to measure relative teacher--student gaps rather than raw student scores.
Groups with larger gaps receive higher rollout quotas and matching training query shares, directing both collection and gradient updates toward unacquired capabilities while keeping total rollouts per round and supervision per update fixed.

We instantiate and evaluate this consolidation setting on RoboTwin 2.0 with task-specific $\pi_{0.5}$ SFT specialists and LIBERO with suite-specific GR00T RL specialists.
At matched trajectory budgets, RoboMOPD improves interval-averaged success over standard MOPD by 15.8 and 6.2 percentage points and achieves 40.4\% and 40.1\% relative reductions in the average maximum teacher--student gap on RoboTwin 2.0 and LIBERO, respectively.
Component analyses further isolate how rollout reuse accelerates multi-task progress across groups while gap-guided allocation helps lagging groups catch up to their specialists.

Our contributions are:
\begin{itemize}[leftmargin=*,itemsep=1pt,topsep=2pt]
  \item We present, to our knowledge, the first formulation of multi-task VLA specialist consolidation as MOPD under a limited, shared environment interaction budget, jointly targeting average success and worst-case teacher--student shortfalls.
  \item We propose RoboMOPD, a framework for flow-based VLAs that combines task-routed analytic-KL flow distillation with rollout reuse and rollout allocation to make better use of collected experience and prioritize task groups that lag behind their specialists.
  \item We establish and evaluate this consolidation setting on RoboTwin 2.0 and LIBERO, covering task-specific SFT and suite-specific RL specialists, and validate RoboMOPD through comparisons with standard MOPD and component analyses.
\end{itemize}
% Declare the overview early so the full-width float can appear on page 3.
\section{Related Work}
\label{sec:related}
\paragraph{Policy distillation for robot learning.}
Consolidating specialized controllers or policies into a shared robot policy has a long history, from guided policy search and divide-and-conquer RL~\cite{levine2013gps,levine2016visuomotor,ghosh2018divide} to recent specialist-to-generalist manipulation frameworks~\cite{tang2024automate,xu2025rldg}.
A central challenge in this transfer is closed-loop deployment: deviations in the student's actions can lead it to observations not covered by teacher demonstrations~\cite{laskey2017dart}.
Interactive imitation learning addresses this mismatch by obtaining expert supervision during learner execution, as in DAgger and its human-guided variants~\cite{ross2011dagger,kelly2019hgdagger}.
When learning from trained policy teachers rather than sparse task rewards alone~\cite{rusu2015policy,schmitt2018kickstarting,czarnecki2019distilling}, dense teacher supervision along student trajectories similarly helps align closed-loop behavior.
Extending such trajectory-level supervision to multiple independently post-trained VLA specialists introduces a shared rollout bottleneck, motivating budget-aware multi-teacher on-policy distillation.

\paragraph{On-policy and multi-teacher distillation.}
In language model post-training, on-policy distillation (OPD) queries teacher feedback on student-generated sequences so training follows the student's own distribution~\cite{lin2020imitkd,agarwal2024gkd,gu2024minillm,ye2026opcd}, and multi-teacher extensions integrate distinct capabilities into one shared model~\cite{ma2026mopd}.
For continuous generative models, Flow-OPD~\cite{fang2026flowopd} and DiffusionOPD~\cite{li2026diffusionopd} apply on-policy velocity or transition matching along student-generated flow and diffusion trajectories.
In closed-loop robotics, student generation governs both environment observations and conditional actions: VLA-OPD and UA-OPD bring single-teacher supervision to VLA rollouts~\cite{zhong2026vlaopd,ren2026uaopd}, FastOPD distills VLAs into lightweight few-step students~\cite{oh2026fastopd}, and concurrent work by Ni et al.~\cite{ni2026multiteacher} consolidates flow-based VLA specialists across LIBERO, Meta-World, and CALVIN.
We focus specifically on interaction-efficient consolidation under a tight, shared rollout budget---spanning both task-specific SFT and suite-specific RL specialists---to improve overall progress while reducing worst-case specialist shortfalls.

\paragraph{Interaction-efficient robot learning.}
Making effective use of costly environment interaction is a longstanding concern in robotic learning~\cite{kober2013survey}.
One line of work extracts more learning from collected experience by replaying stored transitions~\cite{kalashnikov2018qtopt,yarats2022drqv2,luo2024serl,luo2025hilserl} and studying higher update-to-data ratios, regularization, and data sampling~\cite{chen2021redq,hiraoka2022droq,nikishin2022primacy,ball2023rlpd}.
A complementary line decides which experience to collect next via competence- and learning-progress curricula~\cite{baranes2013sagg,portelas2020alpgmm,klink2020selfpaced} or adaptive start-state and goal generation~\cite{florensa2017reverse,florensa2018goal}.
In flow-based robotic MOPD, RoboMOPD adapts both ideas to student-visited supervision: \emph{rollout reuse} exploits decoupled observation collection and conditional flow generation to perform multiple updates on retained observations while refreshing flow states and teacher targets, and \emph{rollout allocation} uses each frozen specialist as a calibrated reference to direct rollout quotas and synchronized query shares toward lagging task groups.

\section{Problem Formulation}
\label{sec:setup}
We consider $K$ manipulation task groups $\{\mathcal G_i\}_{i=1}^{K}$, each with an independently post-trained specialist $\pi_{\phi_i}$ (\cref{fig:motivation}).
A group can be a single task or a task suite; all groups share a robot embodiment and compatible action space, while specialists may arise from different post-training recipes (e.g., SFT or RL) and achieve different competence levels.
Starting from an initial multi-task policy $\pi_{\theta_0}$, we seek a single shared flow-based VLA $\pi_\theta$ that acquires these specialists' capabilities across their target tasks.
The specialists remain frozen during learning, and only the student is deployed at test time, avoiding multi-model maintenance and test-time specialist selection.

To address closed-loop state-distribution mismatch without relying solely on static offline data, we formulate consolidation as multi-teacher on-policy distillation (MOPD) under a tight, shared environment interaction budget.
Learning proceeds over rollout rounds $r=1,2,\ldots$, with a fixed total budget of $T$ student trajectories per round divided across the $K$ groups; after $r$ rounds, the student has consumed $rT$ trajectories.
In each round, $\pi_\theta$ interacts with the environments in a closed loop, and student-visited observations from group $\mathcal G_i$ are routed to its frozen specialist $\pi_{\phi_i}$ to supply on-policy supervision for updating the shared student.

Let $S_i^{\mathrm{eval}}(r)$ and $S_i^{T,\mathrm{eval}}$ denote the independent evaluation success rates of the student after round $r$ and its corresponding specialist, respectively, averaging tasks equally within group $i$.
Because aggregate averages alone can conceal stalled learning on harder groups, we jointly track average success and the maximum teacher--student success-rate gap:
\begin{equation}
\begin{aligned}
\bar S(r)&=\frac{1}{K}\sum_{i=1}^{K}S_i^{\mathrm{eval}}(r),\\
G_{\max}(r)&=\max_i\bigl[S_i^{T,\mathrm{eval}}-S_i^{\mathrm{eval}}(r)\bigr]_+,
\end{aligned}
\label{eq:consolidation-metrics}
\end{equation}
where $[z]_+=\max(z,0)$.
We seek higher $\bar S(r)$ and smaller $G_{\max}(r)$ at matched interaction budgets $rT$ throughout learning.
Because specialists need not be equally successful or optimal, balanced progress means closing shortfalls relative to each group's own specialist rather than equalizing absolute success across groups.
Advancing both objectives under a limited per-round budget $T$ requires extracting more learning from collected trajectories and directing scarce rollouts and supervision toward lagging groups, motivating RoboMOPD in \cref{sec:method}.

\section{RoboMOPD}
\label{sec:method}
RoboMOPD connects student interaction across task groups with supervision from the corresponding specialists (\cref{fig:overview}).
Rollout allocation determines each group's share of collection and supervision; rollout reuse determines how many student updates use the collected observations.

\subsection{Multi-Teacher On-Policy Distillation}
At environment step $t$, the condition $o_t$ contains images, proprioception, and a language instruction for a task in group $i$.
Holding this condition fixed, the student integrates its velocity field $v_\theta(x_\tau,\tau\mid o_t)$ from Gaussian noise at flow time $\tau=1$ to an action chunk $A_t=x_0$ at $\tau=0$, following flow-based action generation~\cite{lipman2023flowmatching,black2024pi0}.
Here $t$ indexes environment interaction, while $\tau$ indexes conditional action generation.
Executing an action prefix changes the environment and yields the next observation, closing the loop.

A distillation query $(o_t,x_\tau,\tau,i)$ combines an observation with a state sampled along the student's conditional flow, its flow time, and the task group.
Group $i$ routes the query to frozen specialist $\pi_{\phi_i}$.
The student and specialist predict velocities at the same $(o_t,x_\tau,\tau)$, using compatible action coordinates and flow time.
The analytic KL loss below compares these predictions, and a batch spanning task groups updates the shared student.

Each collection round contains $T$ student trajectories and supports $R$ updates, each using $B$ queries.
Standard MOPD assigns equal rollout and query shares to all groups and uses $R=1$, collecting fresh student experience after each update.

\subsection{Analytic KL Loss}
For each query in \cref{fig:overview}, we compare the local transitions specified by the student and teacher velocities.
Following the Gaussian transition construction in Flow-OPD~\cite{fang2026flowopd}, we define auxiliary kernels for $\psi\in\{\theta,\phi_i\}$:
\begin{equation}
 \begin{aligned}
 q_\psi^\tau(\cdot\mid x_\tau,o)
 &=\mathcal N(\mu_\psi^\tau,\sigma_\tau^2 I),\\
 \mu_\psi^\tau&=h_\tau(x_\tau)+c_\tau v_\psi(x_\tau,\tau\mid o).
 \end{aligned}
 \label{eq:auxiliary-kernel}
\end{equation}
The base term $h_\tau(x_\tau)$, velocity coefficient $c_\tau$, and standard deviation $\sigma_\tau>0$ follow a shared, fixed schedule.
The common term $h_\tau(x_\tau)$ cancels, and equal covariances give the closed-form KL:
\begin{equation}
 \KL(q_\theta^\tau\|q_{\phi_i}^\tau)
 =\frac{\|\mu_\theta^\tau-\mu_{\phi_i}^\tau\|_2^2}{2\sigma_\tau^2}
 =\frac{c_\tau^2\|v_\theta-v_{\phi_i}\|_2^2}{2\sigma_\tau^2}.
 \label{eq:auxiliary-kl}
\end{equation}
For an action chunk with $m$ elements, our \emph{analytic KL loss} normalizes this divergence per element:
\begin{equation}
 \ell_i=\frac{1}{m}\KL(q_\theta^\tau\|q_{\phi_i}^\tau)
 =w(\tau)\operatorname{MSE}\!\left(v_\theta,\sg[v_{\phi_i}]\right),
 \label{eq:velocity}
\end{equation}
where $w(\tau)=c_\tau^2/(2\sigma_\tau^2)$, MSE averages over the action chunk, and $\sg$ denotes stop-gradient.
Queries and teacher targets are held fixed during each update, so gradients pass only through the student velocity~\cite{li2026diffusionopd}.
Let $\mathcal D_i$ denote the distribution of observations and flow states supplying group $i$'s queries for an update.
Standard MOPD gives each group equal weight:
\begin{equation}
 \mathcal L_{\mathrm{base}}(\theta)
 =\frac{1}{K}\sum_{i=1}^{K}
 \E_{(o,x_\tau,\tau)\sim\mathcal D_i}[\ell_i(o,x_\tau,\tau;\theta)].
 \label{eq:base-mopd}
\end{equation}
Equal query counts implement this objective; allocation changes the counts while retaining the same per-query loss.
Both rollout trajectories and distillation queries use ODE integration from random initial noise, without intermediate SDE noise.
The Gaussian kernels define a local supervision loss, not the sampler or a KL between complete policies; schedule and sampling details appear in Appendix~\ref{app:loss}.

\begin{figure}[t]
\centering
\includegraphics[width=\columnwidth]{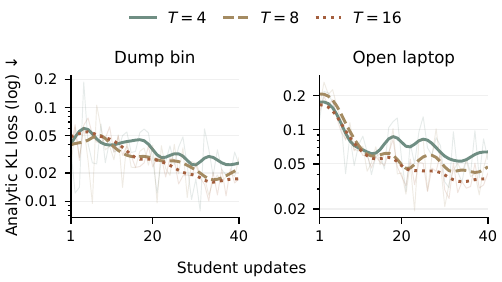}
\caption{\textbf{Rollout budget affects optimization.} Single-teacher OPD on two RoboTwin tasks with $B=256$ and $R=1$: $T\in\{4,8,16\}$ trajectories per round. Thin lines show raw analytic KL loss over updates 1--40; thick lines use Gaussian smoothing ($\sigma=2$ updates). One run per task--budget configuration. Appendix~\ref{app:additional-results} includes all four budgets and full loss curves.}
\label{fig:rollout-budget}
\end{figure}

\begin{figure}[t]
  \centering
  \includegraphics[width=\linewidth]{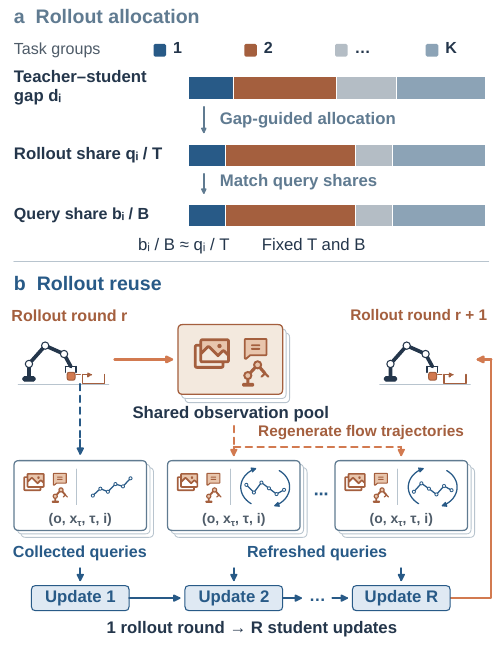}
  \caption{\textbf{Interaction-efficient MOPD.} \emph{(a) Rollout allocation:} teacher--student success gaps determine rollout quotas $q_i$; query counts $b_i$ follow the realized shares $q_i/T$, with $T$ and $B$ fixed. Bars illustrate normalized gaps and realized shares; grey denotes omitted groups. \emph{(b) Rollout reuse:} update 1 uses collected queries. Before updates $2,\ldots,R$, we resample retained observations, regenerate flow states under the updated student, and query the routed teachers. The next collection round replaces the observation pool.}
  \label{fig:efficiency}
\end{figure}

\paragraph{Sensitivity to rollout budget.}
\label{sec:rollout-budget}
Even with a fixed distillation batch size ($B=256$) and $R=1$, a single-teacher training-loss diagnostic shows that OPD optimization remains sensitive to the per-round rollout budget $T$ (\cref{fig:rollout-budget}): larger $T$ lowers the analytic KL loss over much of the displayed interval, but consumes proportionally more environment trajectories per update.
When a tight total budget $T$ is shared across $K$ task groups, scaling rollouts freely is prohibitive, and uniform division leaves each group with an even smaller quota.
This bottleneck motivates improving rollout efficiency along two complementary axes (\cref{fig:efficiency}): reallocating the fixed budget $T$ toward lagging groups (\cref{sec:allocation}), and extracting more updates from each collected observation pool without additional environment rollouts (\cref{sec:reuse}).

\subsection{Rollout Allocation}
\label{sec:allocation}
Allocation directs interaction and learning toward groups where the student lags behind its specialist (\cref{fig:efficiency}a).
Let $S_i^T$ be a fixed teacher success reference and $\widehat S_i^{(r)}$ the student's recent training-rollout success before round $r$, both averaged equally over tasks in group $i$.
After initial uniform collection, positive gaps measure these shortfalls, and squaring them emphasizes groups with larger gaps:
\begin{equation}
 d_i^{(r)}=[S_i^T-\widehat S_i^{(r)}]_+,\qquad
 p_i^{(r)}=\frac{(d_i^{(r)})^2}{\sum_{j=1}^{K}(d_j^{(r)})^2}.
 \label{eq:allocation}
\end{equation}
Comparing each group with its own specialist distinguishes a student shortfall from difficulty shared by both policies.
The priorities guide rollout quotas $q_i^{(r)}$ with $\sum_i q_i^{(r)}=T$ and minimum group coverage; all-zero gaps give uniform priorities.
Success estimation, decision intervals, and constrained integer allocation are detailed in Appendix~\ref{app:training-details}.

More rollouts expand a group's observation pool, but equal query counts would leave its share of gradient queries in each update unchanged.
We therefore synchronize query counts $b_i^{(r)}$ with realized rollout quotas:
\begin{equation}
 \sum_i b_i^{(r)}=B,\qquad
 \frac{b_i^{(r)}}{B}\approx\frac{q_i^{(r)}}{T}.
 \label{eq:query-allocation}
\end{equation}
For student update $u$ in round $r$, we draw $b_i^{(r)}$ queries from group $i$ using observations sampled uniformly from its pool.
Let $\widehat{\mathcal L}_i^{(r,u)}(\theta)$ be the mean analytic KL loss of these queries. The batch mean is
\begin{equation}
 \widehat{\mathcal L}^{(r,u)}(\theta)
 =\sum_{i=1}^{K}\frac{b_i^{(r)}}{B}
 \widehat{\mathcal L}_i^{(r,u)}(\theta).
 \label{eq:sync}
\end{equation}
Its coefficient $b_i^{(r)}/B$ follows from batch composition, with no additional group loss multiplier.

\subsection{Rollout Reuse}
\label{sec:reuse}
Because conditional flow integration depends only on a fixed observation $o$ and the current student velocity field, collected observations can support further flow supervision without additional environment rollouts.
Rollout reuse leverages this decoupling to perform $R$ updates from one collected observation pool, regenerating conditional flow trajectories between updates so flow states and routed teacher targets remain aligned with the updated student (\cref{fig:efficiency}b).
At round $r$, policy $\pi_{\theta_{r,0}}$ collects the allocated trajectories into an observation pool $\mathcal O_r$, with group pools $\mathcal O_{r,i}$.
The first update uses queries from the collected flow trajectories.
For later updates, we resample observations from the full retained pool according to the group query counts.
Let $\theta_{r,u}$ denote the student after $u$ updates.
Before update $u+1$, we sample $o\sim\operatorname{Unif}(\mathcal O_{r,i})$ and new noise $x_1\sim\mathcal N(0,I)$, then integrate under the current student:
\begin{equation}
 x_{\tau_{k+1}}=x_{\tau_k}-\Delta\,
 v_{\theta_{r,u}}(x_{\tau_k},\tau_k\mid o).
 \label{eq:flow-refresh}
\end{equation}
Here $L$ is the number of ODE steps, $\tau_k=1-k/L$, $\Delta=1/L$, and $u=1,\ldots,R-1$.
The routed teacher supplies new targets at sampled states along this trajectory, and \cref{eq:sync} updates the student.
After $R$ updates, the updated policy collects new trajectories and replaces the pool (\cref{alg:training}).
Flow states follow the updated student, while observations still come from the policy that collected them.
With $R$ fixed per run, each round supports $RB$ supervised queries from $T$ trajectories, adding flow generation and optimization at the same trajectory budget.

\begin{algorithm}[t]
\caption{RoboMOPD training}
\label{alg:training}
\small
\algrenewcommand{\algorithmicindent}{1em}
\algrenewcommand{\algorithmicrequire}{\textbf{Input:}}
\begin{algorithmic}[1]
\Require Student $\theta_0$, teachers $\{\phi_i\}$, references $\{S_i^T\}$;
\Statex \hspace{1em} rollout budget $T$, query batch $B$, reuse factor $R$
\State $\theta\gets\theta_0$; initialize uniform rollout quotas
\For{each rollout round $r$}
  \State Update $q_i$ when scheduled; set query counts $b_i$ using \cref{eq:allocation,eq:query-allocation}
  \State Collect $T$ student trajectories; retain observations $\mathcal O_r$ and collected flow samples
  \For{updates $u=1,\ldots,R$}
    \State Sample $B$ collected queries if $u=1$; otherwise refresh queries under $\theta$ (\cref{eq:flow-refresh}), using counts $b_i$
    \State Update $\theta$ with routed teacher supervision (\cref{eq:sync})
  \EndFor
  \State Record per-task rollout outcomes for future allocation
\EndFor
\end{algorithmic}
\end{algorithm}

% Generated by scripts/make_robotwin_current_figures.py; do not edit values.
\newcommand{\robotwinCurrentRows}{%
Initialization & -- & 59.0 & 41.0 & 35.0 & 79.0 & 53.5 & 58.0 \\
Routed specialists & -- & 88.0 & 99.0 & 90.0 & 95.0 & 93.0 & 0.0 \\
\midrule
Uniform-R1 & 2 & 76.5 & 79.0 & 40.0 & 80.5 & $69.0\,\pm\,2.8$ & $50.0\,\pm\,1.4$ \\
Uniform-R2 & 2 & 78.0 & 91.0 & 51.0 & 86.5 & $76.6\,\pm\,1.2$ & $39.0\,\pm\,12.7$ \\
Adaptive-R1 & 2 & 72.5 & 81.5 & 47.0 & 88.5 & $72.4\,\pm\,5.5$ & $43.0\,\pm\,7.1$ \\
Adaptive-R2 & 2 & 72.0 & 84.0 & 64.0 & 86.5 & $76.6\,\pm\,6.5$ & $26.0\,\pm\,4.2$ \\
}
\newcommand{\rwUniformROneSuccessAuc}{56.99}
\newcommand{\rwUniformROneSuccessAucSd}{4.79}
\newcommand{\rwUniformROneGapAuc}{65.60}
\newcommand{\rwUniformROneGapAucSd}{7.92}
\newcommand{\rwAdaptiveROneSuccessAuc}{63.00}
\newcommand{\rwAdaptiveROneSuccessAucSd}{3.25}
\newcommand{\rwAdaptiveROneGapAuc}{58.20}
\newcommand{\rwAdaptiveROneGapAucSd}{12.87}
\newcommand{\rwUniformRTwoSuccessAuc}{72.34}
\newcommand{\rwUniformRTwoSuccessAucSd}{2.35}
\newcommand{\rwUniformRTwoGapAuc}{46.65}
\newcommand{\rwUniformRTwoGapAucSd}{1.34}
\newcommand{\rwAdaptiveRTwoSuccessAuc}{72.79}
\newcommand{\rwAdaptiveRTwoSuccessAucSd}{2.88}
\newcommand{\rwAdaptiveRTwoGapAuc}{39.10}
\newcommand{\rwAdaptiveRTwoGapAucSd}{0.57}
\newcommand{\rwUniformROneSuccessFullAuc}{51.81}
\newcommand{\rwUniformROneSuccessFullAucSd}{2.70}
\newcommand{\rwUniformROneGapFullAuc}{73.75}
\newcommand{\rwUniformROneGapFullAucSd}{5.04}
\newcommand{\rwAdaptiveROneSuccessFullAuc}{54.99}
\newcommand{\rwAdaptiveROneSuccessFullAucSd}{2.13}
\newcommand{\rwAdaptiveROneGapFullAuc}{68.50}
\newcommand{\rwAdaptiveROneGapFullAucSd}{9.37}
\newcommand{\rwUniformRTwoSuccessFullAuc}{63.99}
\newcommand{\rwUniformRTwoSuccessFullAucSd}{0.63}
\newcommand{\rwUniformRTwoGapFullAuc}{56.50}
\newcommand{\rwUniformRTwoGapFullAucSd}{1.24}
\newcommand{\rwAdaptiveRTwoSuccessFullAuc}{64.87}
\newcommand{\rwAdaptiveRTwoSuccessFullAucSd}{2.77}
\newcommand{\rwAdaptiveRTwoGapFullAuc}{51.06}
\newcommand{\rwAdaptiveRTwoGapFullAucSd}{1.24}
\newcommand{\rwUniformROneSuccessEnd}{69.00}
\newcommand{\rwUniformROneGapEnd}{50.00}
\newcommand{\rwAdaptiveROneSuccessEnd}{72.38}
\newcommand{\rwAdaptiveROneGapEnd}{43.00}
\newcommand{\rwUniformRTwoSuccessEnd}{76.62}
\newcommand{\rwUniformRTwoGapEnd}{39.00}
\newcommand{\rwAdaptiveRTwoSuccessEnd}{76.62}
\newcommand{\rwAdaptiveRTwoGapEnd}{26.00}
\newcommand{\robotwinSeedNote}{All four methods use 2 training seeds (0, 1).}

% Generated by scripts/make_libero_current_figures.py; do not edit values.
\newcommand{\lbUniformROneSuccessAuc}{68.89}
\newcommand{\lbUniformROneSuccessAucSd}{0.08}
\newcommand{\lbUniformROneSuccessFullAuc}{65.66}
\newcommand{\lbUniformROneSuccessFullAucSd}{0.66}
\newcommand{\lbUniformROneSuccessEnd}{75.78}
\newcommand{\lbUniformROneGapAuc}{34.94}
\newcommand{\lbUniformROneGapAucSd}{1.74}
\newcommand{\lbUniformROneGapFullAuc}{37.88}
\newcommand{\lbUniformROneGapFullAucSd}{2.12}
\newcommand{\lbUniformROneGapEnd}{21.55}
\newcommand{\lbAdaptiveROneSuccessAuc}{67.58}
\newcommand{\lbAdaptiveROneSuccessAucSd}{2.46}
\newcommand{\lbAdaptiveROneSuccessFullAuc}{65.07}
\newcommand{\lbAdaptiveROneSuccessFullAucSd}{0.85}
\newcommand{\lbAdaptiveROneSuccessEnd}{75.83}
\newcommand{\lbAdaptiveROneGapAuc}{31.46}
\newcommand{\lbAdaptiveROneGapAucSd}{3.71}
\newcommand{\lbAdaptiveROneGapFullAuc}{34.55}
\newcommand{\lbAdaptiveROneGapFullAucSd}{2.06}
\newcommand{\lbAdaptiveROneGapEnd}{21.70}
\newcommand{\lbUniformRTwoSuccessAuc}{76.95}
\newcommand{\lbUniformRTwoSuccessAucSd}{0.25}
\newcommand{\lbUniformRTwoSuccessFullAuc}{73.25}
\newcommand{\lbUniformRTwoSuccessFullAucSd}{0.31}
\newcommand{\lbUniformRTwoSuccessEnd}{79.88}
\newcommand{\lbUniformRTwoGapAuc}{22.54}
\newcommand{\lbUniformRTwoGapAucSd}{1.30}
\newcommand{\lbUniformRTwoGapFullAuc}{26.38}
\newcommand{\lbUniformRTwoGapFullAucSd}{1.19}
\newcommand{\lbUniformRTwoGapEnd}{17.65}
\newcommand{\lbAdaptiveRTwoSuccessAuc}{75.06}
\newcommand{\lbAdaptiveRTwoSuccessAucSd}{2.21}
\newcommand{\lbAdaptiveRTwoSuccessFullAuc}{70.89}
\newcommand{\lbAdaptiveRTwoSuccessFullAucSd}{1.19}
\newcommand{\lbAdaptiveRTwoSuccessEnd}{79.83}
\newcommand{\lbAdaptiveRTwoGapAuc}{20.94}
\newcommand{\lbAdaptiveRTwoGapAucSd}{2.80}
\newcommand{\lbAdaptiveRTwoGapFullAuc}{26.50}
\newcommand{\lbAdaptiveRTwoGapFullAucSd}{2.39}
\newcommand{\lbAdaptiveRTwoGapEnd}{15.05}
\newcommand{\liberoCurrentRows}{%
Initialization (reference) & 71.2 & 76.8 & 52.8 & 60.4 & 65.30 & 29.70 \\
Routed specialists & 92.5 & 96.5 & 82.5 & 90.0 & 90.38 & 0.00 \\
\midrule
Uniform-R1 & 79.9 & 91.4 & 62.5 & 69.3 & $75.78\,\pm\,0.25$ & $21.55\,\pm\,1.20$ \\
Uniform-R2 & 83.4 & 93.1 & 67.3 & 75.7 & $79.88\,\pm\,0.04$ & $17.65\,\pm\,4.03$ \\
Adaptive-R1 & 76.2 & 91.4 & 60.8 & 74.9 & $75.83\,\pm\,1.45$ & $21.70\,\pm\,0.00$ \\
Adaptive-R2 & 81.9 & 90.9 & 71.3 & 75.2 & $79.83\,\pm\,0.11$ & $15.05\,\pm\,3.61$ \\
}

% Generated by scripts/make_experiment_analysis.py; do not edit values.
\newcommand{\rwMainTeacherSuccess}{93.00}
\newcommand{\rwMainInitialSuccess}{53.50}
\newcommand{\rwMainStandardSuccess}{69.00}
\newcommand{\rwMainFullSuccess}{76.63}
\newcommand{\lbMainTeacherSuccess}{90.38}
\newcommand{\lbMainInitialSuccess}{65.30}
\newcommand{\lbMainStandardSuccess}{75.78}
\newcommand{\lbMainFullSuccess}{79.83}
\begin{table*}[!t]
\centering\normalsize\setlength{\tabcolsep}{3pt}
\caption{\textbf{Main results.} Checkpoint columns show group success and its mean; learning columns average success and maximum gap over the indicated rounds (normalized AUC). For online methods, group columns show two-seed means; the three summary columns show mean $\pm$ sample SD. Bold marks the better mean between Standard MOPD and RoboMOPD, excluding specialist references. Each $\Delta$ row reports RoboMOPD minus Standard MOPD in pp (with relative reduction in parentheses for the average maximum gap). Initial students and specialists use single reference evaluations. RoboTwin uses 100 episodes/task. LIBERO checkpoint scores use 50, while its specialists and learning curves use 20. Standard MOPD uses uniform allocation and $R=1$; RoboMOPD uses adaptive allocation and $R=2$.}
\label{tab:main-results}
\begin{tabular*}{\textwidth}{@{\extracolsep{\fill}}lccccccc@{}}
\toprule
\textbf{\textit{(a) RoboTwin 2.0}} & \multicolumn{5}{c}{\shortstack{\textbf{Checkpoint performance}\\Round 40; success (\%) $\uparrow$}} & \multicolumn{2}{c}{\shortstack{\textbf{Learning progress}\\Rounds 15--40}} \\
\cmidrule(lr){2-6}\cmidrule(lr){7-8}
\textbf{Method} & \shortstack{\textbf{Open}\\\textbf{laptop}} & \shortstack{\textbf{Handover}\\\textbf{mic}} & \textbf{Dump bin} & \shortstack{\textbf{Stack two}\\\textbf{bowls}} & \shortstack{\textbf{Mean}\\(\%) $\uparrow$} & \shortstack{\textbf{Avg. success}\\(\%) $\uparrow$} & \shortstack{\textbf{Avg. max gap}\\(pp) $\downarrow$} \\
\midrule
Routed specialists & 88.0 & 99.0 & 90.0 & 95.0 & 93.00 & \missing & \missing \\
\midrule
Initial student & 59.0 & 41.0 & 35.0 & 79.0 & 53.50 & \missing & \missing \\
\addlinespace[4pt]
Standard MOPD & \textbf{76.5} & 79.0 & 40.0 & 80.5 & $69.00\pm2.83$ & $56.99\pm4.79$ & $65.60\pm7.92$ \\
\textbf{RoboMOPD} & 72.0 & \textbf{84.0} & \textbf{64.0} & \textbf{86.5} & $\mathbf{76.63}\pm6.54$ & $\mathbf{72.79}\pm2.88$ & $\mathbf{39.10}\pm0.57$ \\
\addlinespace[2pt]
\textit{$\Delta$ vs.\ Standard} & $-4.5$ & $+5.0$ & $+24.0$ & $+6.0$ & $+7.63$ & $+15.80$ & $-26.50$ ($-40.4\%$) \\
\specialrule{0.4pt}{3pt}{2pt}
\specialrule{0.4pt}{0pt}{6pt}
\textbf{\textit{(b) LIBERO}} & \multicolumn{5}{c}{\shortstack{\textbf{Checkpoint performance}\\Round 80; success (\%) $\uparrow$}} & \multicolumn{2}{c}{\shortstack{\textbf{Learning progress}\\Rounds 20--80}} \\
\cmidrule(lr){2-6}\cmidrule(lr){7-8}
\textbf{Method} & \textbf{Spatial} & \textbf{Object} & \textbf{Goal} & \textbf{Long} & \shortstack{\textbf{Mean}\\(\%) $\uparrow$} & \shortstack{\textbf{Avg. success}\\(\%) $\uparrow$} & \shortstack{\textbf{Avg. max gap}\\(pp) $\downarrow$} \\
\midrule
Routed specialists & 92.5 & 96.5 & 82.5 & 90.0 & 90.38 & \missing & \missing \\
\midrule
Initial student & 71.2 & 76.8 & 52.8 & 60.4 & 65.30 & \missing & \missing \\
\addlinespace[4pt]
Standard MOPD & 79.9 & \textbf{91.4} & 62.5 & 69.3 & $75.78\pm0.25$ & $68.89\pm0.08$ & $34.94\pm1.74$ \\
\textbf{RoboMOPD} & \textbf{81.9} & 90.9 & \textbf{71.3} & \textbf{75.2} & $\mathbf{79.83}\pm0.11$ & $\mathbf{75.06}\pm2.21$ & $\mathbf{20.94}\pm2.80$ \\
\addlinespace[2pt]
\textit{$\Delta$ vs.\ Standard} & $+2.0$ & $-0.5$ & $+8.8$ & $+5.9$ & $+4.05$ & $+6.17$ & $-14.00$ ($-40.1\%$) \\
\bottomrule
\end{tabular*}
\end{table*}

\section{Experiments}
\label{sec:experiments}
We evaluate RoboMOPD on RoboTwin 2.0 and LIBERO, instantiating specialist consolidation at the level of individual tasks and multi-task suites.

\subsection{Experimental Setup}
\label{sec:experimental-setup}
On RoboTwin 2.0~\cite{chen2025robotwin2}, we consider four complex bimanual manipulation tasks: Open laptop, Handover mic, Dump bin, and Stack two bowls.
Each task forms one group in our problem formulation and has its own $\pi_{0.5}$ specialist~\cite{pi2025pi05,nie2026pace}, trained through task-specific supervised fine-tuning (SFT).
We consolidate these four frozen specialists into a shared $\pi_{0.5}$ student initialized by joint SFT on demonstrations from all four tasks.

On LIBERO~\cite{liu2023libero}, each of the Spatial, Object, Goal, and Long suites forms one task group containing ten manipulation tasks.
We use four suite-specific GR00T N1.5 specialists~\cite{nvidia2025groot}, trained with proximal policy optimization (PPO)~\cite{schulman2017ppo} and released by RLinf~\cite{zang2026rlinfvla}; checkpoint sources are listed in Appendix~\ref{app:training-details}.
The GR00T N1.5 student is initialized with offline distillation.
This setting consolidates four multi-task specialists into one policy covering all 40 tasks, testing the same framework with capabilities defined over task suites.
Within each benchmark, all online methods share the same initialized student, frozen specialists, query batch size, and two training seeds (training and evaluation protocols in Appendix~\ref{app:training-details}).

\subsection{Main Results}
\label{sec:main-results}
\begin{figure*}[!t]
\centering
\includegraphics[width=\textwidth]{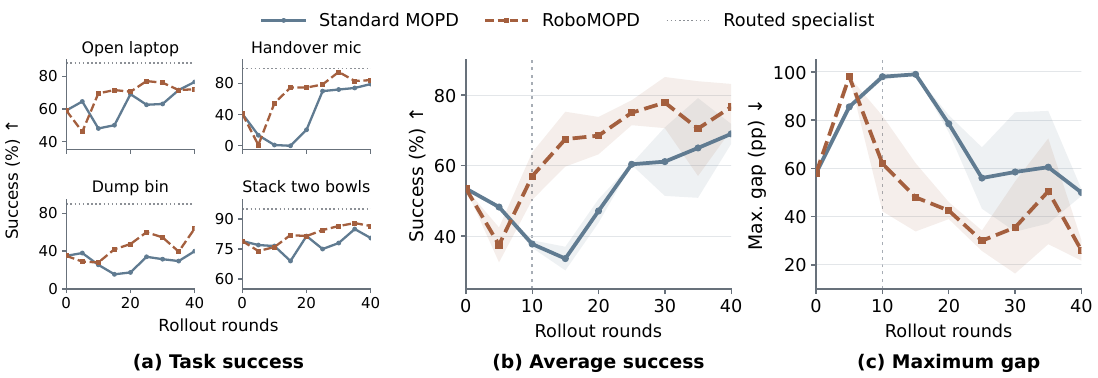}
\caption{\textbf{Main results on RoboTwin 2.0.} Each round collects 32 trajectories; evaluation uses 100 episodes/task. Curves show two-seed means; bands in (b,c) show sample SDs. Maximum success-rate gaps are computed across tasks per seed before averaging. Horizontal dotted lines denote specialists; vertical dashed lines mark the ten-round allocation warmup boundary.}
\label{fig:robotwin-main}
\end{figure*}

\begin{figure*}[!t]
\centering
\includegraphics[width=\textwidth]{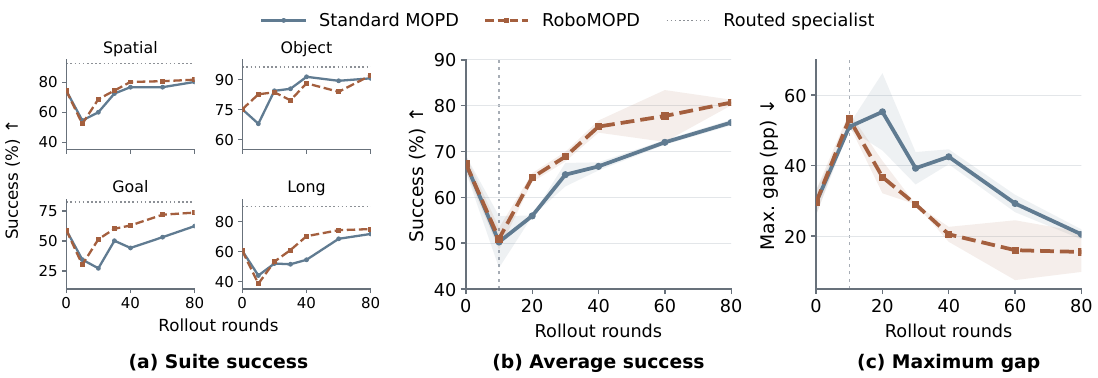}
\caption{\textbf{Main results on LIBERO.} Each round collects 64 trajectories; evaluation uses 20 episodes/task in four ten-task suites. Curves show two-seed means; bands in (b,c) show sample SDs. Maximum success-rate gaps are computed across suite means per seed before averaging. Horizontal dotted lines denote specialists; vertical dashed lines mark the ten-round allocation warmup boundary.}
\label{fig:libero-main}
\end{figure*}

\begin{table*}[!t]
\centering
% Numerical macros are generated by the two benchmark figure scripts.
% Float wrapper is in sec/5_experiments.tex to keep the table above its figure.
\begingroup
\centering\small\setlength{\tabcolsep}{4pt}
\caption{\textbf{Component ablations.} Interval averages (two-seed mean $\pm$ SD). Reuse selects $R=2$ versus $R=1$; allocation selects adaptive versus uniform rollout and query shares. Both $\Delta$ rows report RoboMOPD minus the corresponding ablation in pp.}
\label{tab:component-ablation}
\begin{tabular*}{\textwidth}{@{\extracolsep{\fill}}lcccccc@{}}
\toprule
 & \multicolumn{2}{c}{Rollout components} & \multicolumn{2}{c}{RoboTwin (15--40 rounds)} & \multicolumn{2}{c}{LIBERO (20--80 rounds)} \\
\cmidrule(lr){2-3}\cmidrule(lr){4-5}\cmidrule(lr){6-7}
Configuration & Reuse & Allocation & Success (\%) $\uparrow$ & Max. gap (pp) $\downarrow$ & Success (\%) $\uparrow$ & Max. gap (pp) $\downarrow$ \\
\midrule
w/o rollout reuse & --- & $\checkmark$ & $\rwAdaptiveROneSuccessAuc\pm\rwAdaptiveROneSuccessAucSd$ & $\rwAdaptiveROneGapAuc\pm\rwAdaptiveROneGapAucSd$ & $\lbAdaptiveROneSuccessAuc\pm\lbAdaptiveROneSuccessAucSd$ & $\lbAdaptiveROneGapAuc\pm\lbAdaptiveROneGapAucSd$ \\
w/o adaptive allocation & $\checkmark$ & --- & $\rwUniformRTwoSuccessAuc\pm\rwUniformRTwoSuccessAucSd$ & $\rwUniformRTwoGapAuc\pm\rwUniformRTwoGapAucSd$ & $\lbUniformRTwoSuccessAuc\pm\lbUniformRTwoSuccessAucSd$ & $\lbUniformRTwoGapAuc\pm\lbUniformRTwoGapAucSd$ \\
\midrule
\textbf{RoboMOPD} & $\checkmark$ & $\checkmark$ & $\rwAdaptiveRTwoSuccessAuc\pm\rwAdaptiveRTwoSuccessAucSd$ & $\rwAdaptiveRTwoGapAuc\pm\rwAdaptiveRTwoGapAucSd$ & $\lbAdaptiveRTwoSuccessAuc\pm\lbAdaptiveRTwoSuccessAucSd$ & $\lbAdaptiveRTwoGapAuc\pm\lbAdaptiveRTwoGapAucSd$ \\
\midrule
% Differences use unrounded per-seed values in data/experiment_analysis/metric_auc_by_seed.csv.
Effect of reuse ($\Delta$, pp) &  &  & $+9.79$ & $-19.10$ & $+7.48$ & $-10.52$ \\
Effect of allocation ($\Delta$, pp) &  &  & $+0.45$ & $-7.55$ & $-1.89$ & $-1.60$ \\
\bottomrule
\end{tabular*}
\par\endgroup

\par\vspace{5pt}
\begin{minipage}{\textwidth}
\makeatletter\def\@captype{figure}\makeatother
\centering
\includegraphics[width=\linewidth]{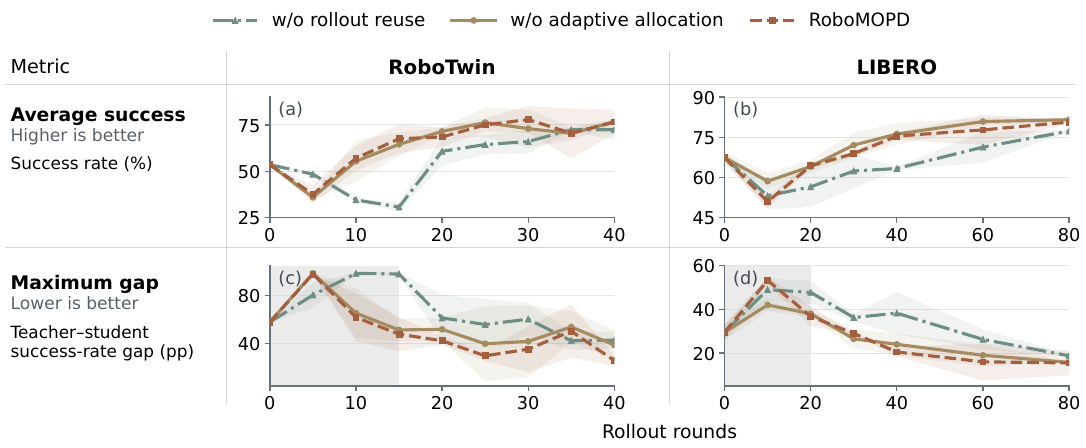}
\caption{\textbf{Component analysis.} RoboMOPD and both ablations from \cref{tab:component-ablation}: (a,b) average success; (c,d) maximum success-rate gap. Grey regions in (c,d) mark rounds 0--15 and 0--20 before the respective averaging intervals. Lines and bands show two-seed means and sample SDs; gaps are computed per seed.}
\label{fig:component-analysis}
\end{minipage}
\end{table*}

We compare RoboMOPD with standard MOPD using average success and the maximum teacher--student success-rate gap defined in \cref{eq:consolidation-metrics}.
Success rates are reported in \%, and all gaps and changes in percentage points (pp).
Learning-progress summaries average these metrics after the initial uniform warmup and first allocation decision---rounds 15--40 on RoboTwin 2.0 and rounds 20--80 on LIBERO---using normalized trapezoidal AUC (Appendix~\ref{app:additional-results}).

\Needspace{6\baselineskip}
\begin{questionbox}
\textbf{Question:} Does RoboMOPD improve multi-task learning over standard MOPD under the same rollout budget?
\end{questionbox}

\paragraph{RoboTwin 2.0.}
\label{sec:robotwin-main}
With the same 32 trajectories per round, RoboMOPD improves interval-averaged success by 15.80~pp and reduces the average maximum gap by 26.50~pp (a 40.4\% relative reduction, from 65.60 to 39.10~pp) relative to standard MOPD (\cref{tab:main-results,fig:robotwin-main}).
Interval-averaged success rises on all four tasks, led by Handover mic and Dump bin.
At the round-40 checkpoint, RoboMOPD reaches \rwMainFullSuccess\% mean success versus \rwMainStandardSuccess\% for standard MOPD (+7.63~pp), advancing from the \rwMainInitialSuccess\% initialization while still trailing the \rwMainTeacherSuccess\% routed specialists; process and endpoint gains also differ, as Open laptop finishes below standard MOPD (72.0\% vs.\ 76.5\%) despite its positive interval-averaged gain.

\paragraph{LIBERO.}
\label{sec:libero-main}
With 64 trajectories per round, RoboMOPD improves interval-averaged success by 6.17~pp and reduces the average maximum gap by 14.00~pp (a 40.1\% relative reduction, from 34.94 to 20.94~pp; \cref{tab:main-results,fig:libero-main}).
The strongest interval-averaged gains are on Goal and Long, while Object declines relative to standard MOPD, revealing a trade-off across suites.
At round 80, RoboMOPD reaches \lbMainFullSuccess\% mean success versus \lbMainStandardSuccess\% for standard MOPD (+4.05~pp; routed specialists at \lbMainTeacherSuccess\%), with all four suites improving over the \lbMainInitialSuccess\% initialization.

Averaging over the full displayed intervals gives the same direction of improvement on both aggregate metrics (Appendix~\ref{app:additional-results}).
\begin{keytakeaway}
\textbf{Takeaway.} At matched trajectory budgets, RoboMOPD improves average success and reduces the largest specialist shortfalls during learning on both benchmarks, relative to standard MOPD.
\end{keytakeaway}

\subsection{Component Analysis}
\label{sec:ablations}
\Cref{tab:component-ablation,fig:component-analysis} compare RoboMOPD with two ablations: removing rollout reuse ($R=2\rightarrow1$), or removing adaptive allocation (uniform rollout quotas and query shares at $R=2$).
Both comparisons retain the same initialization, teachers, per-round trajectory budget, and per-update training settings.
Adaptive runs follow the same allocation rule, with quotas responding to each student's outcomes.

\Needspace{6\baselineskip}
\begin{questionbox}
\textbf{Question:} Can further updates on collected observations improve learning without more rollouts?
\end{questionbox}
\paragraph{Rollout reuse.}
At the same trajectory budget, a second update per collection round ($R=2$) improves interval-averaged success by 9.79~pp on RoboTwin and 7.48~pp on LIBERO, while reducing the average maximum gap by 19.10 and 10.52~pp, respectively (\cref{tab:component-ablation,fig:component-analysis}).
Interval-averaged success improves in every task group, with the largest gains on Dump bin and Goal, respectively.
The comparison under uniform allocation also favors reuse (Appendix~\ref{app:additional-results}).
This gain trades inexpensive flow refresh and gradient updates for scarce environment trajectories; varying $R\in\{1,2,4\}$ (Appendix~\ref{app:reuse-factor}) further raises interval-averaged success on LIBERO (75.06\% to 80.72\%) but saturates on RoboTwin (72.91\% vs.\ 72.79\%), making $R=2$ a balanced default.
\begin{keytakeaway}
\textbf{Takeaway.} Collected observations support further useful updates across task groups without additional robot trajectories.
\end{keytakeaway}

\Needspace{6\baselineskip}
\begin{questionbox}
\textbf{Question:} Does adaptive allocation help lagging task groups catch up to their specialists?
\end{questionbox}
\paragraph{Rollout allocation.}
With reuse fixed at $R=2$, allocation reduces the average maximum gap on RoboTwin by 7.55~pp, with a small $+0.45$~pp change in average success (\cref{tab:component-ablation,fig:component-analysis}(a,c)).
Dump bin determines the maximum gap throughout the reported interval under uniform allocation in both seeds, and adaptive allocation improves its interval-averaged success in both.
Changes on other tasks partly offset the gain in mean success, so the average alone would obscure the benefit for the lagging capability.

On LIBERO, allocation yields a smaller 1.60~pp reduction in average maximum gap accompanied by a 1.89~pp decrease in average success (\cref{fig:component-analysis}(b,d)).
Goal improves in both seeds, while Spatial and Object decline.
Goal and Long account for the largest gaps under uniform allocation and receive most of the post-warmup budget under adaptive allocation (Appendix~\ref{app:additional-results}); however, while Goal catches up steadily, the longer-horizon Long suite closes its gap more slowly and still accounts for most of the largest gaps, so shifting rollouts away from Spatial and Object creates a trade-off in mean success.
The full four-configuration comparison appears in Appendix~\ref{app:additional-results}.
\begin{keytakeaway}
\textbf{Takeaway.} Allocation most clearly improves lagging-task progress on RoboTwin; LIBERO shows a smaller maximum-gap benefit and a trade-off in average success.
\end{keytakeaway}

\section{Conclusion}
We studied the consolidation of independently post-trained VLA specialists into one shared multi-task policy under a limited environment interaction budget.
RoboMOPD addresses this formulation through task-routed flow distillation, integrating rollout reuse and rollout allocation to govern how robot interaction supports learning.
Across RoboTwin 2.0 and LIBERO, reuse improves average success during learning at matched trajectory budgets under both uniform and adaptive allocation.
Allocation reduces the maximum teacher--student gap averaged over the reported intervals, helping lagging task groups catch up with benchmark-dependent trade-offs in average success.
Together, the two mechanisms achieve higher success and a smaller maximum gap, averaged over the reported intervals, than standard MOPD on both benchmarks.

\paragraph{Limitations and future work.}
First, physical-robot deployment and generalization beyond the specialists' target tasks remain untested; these require evaluation under real-world variation and on new tasks.
Second, RoboMOPD does not detect unreliable teacher targets at student-visited states, motivating methods that assess whether teacher supervision should be trusted before applying it.
Third, we do not adapt the reuse factor to policy changes or estimate the learning gains from additional rollouts when allocating them: a larger success gap does not necessarily imply a larger benefit from more data.

\section*{LLM Usage Statement}
Large language models were used to assist with research discussions, coding, preliminary analysis, literature searches, and manuscript preparation, including table formatting and plotting scripts.
The authors are responsible for the experimental design and for independently verifying all empirical results, scientific claims, and citations, and take full responsibility for the integrity and accuracy of this work.

{\small\bibliographystyle{IEEEtranN}\bibliography{main}}
\clearpage
\twocolumn[
  \begin{center}
    {\Large\bfseries Appendix\par}
    \vspace{1em}
  \end{center}
]
\appendices
\setcounter{equation}{0}
\setcounter{figure}{0}
\setcounter{table}{0}
\setcounter{algorithm}{0}
\renewcommand{\theequation}{S\arabic{equation}}
\renewcommand{\thefigure}{S\arabic{figure}}
\renewcommand{\thetable}{S\arabic{table}}
\renewcommand{\thealgorithm}{S\arabic{algorithm}}
\section{Additional Method Details}
\label{app:loss}
This section specifies the Gaussian transitions used to define the loss, derives the resulting timestep weights, and explains their use with ODE sampling.

\subsection{Gaussian Transition Construction}
\label{app:transition-schedule}
We follow \cref{sec:method}: $\theta$ denotes the student parameters, $\phi_i$ denotes the frozen specialist parameters for group $i$, and $o$ is the observation condition, with the environment index $t$ omitted.
We write the loss over $m$ supervised action elements, with $x_\tau\in\mathbb R^m$ denoting the corresponding flow state; $x_0$ is the action endpoint and $x_1$ is the Gaussian-noise endpoint.
We use $L\geq2$ Euler steps, with $\tau_k=1-k/L$ for $k=0,\ldots,L$ and step size $\Delta=1/L$.
Supervision uses $k=0,\ldots,L-1$, excluding the terminal action state.
For a fixed query $(o,x_{\tau_k},\tau_k,i)$, write $v_\psi=v_\psi(x_{\tau_k},\tau_k\mid o)$ for $\psi\in\{\theta,\phi_i\}$, omitting shared conditioning below.

At the current state, the linear flow parameterization gives local estimates of the action and noise endpoints:
\begin{equation}
 \widehat x_{0,\psi}=x_{\tau_k}-\tau_k v_\psi,\qquad
 \widehat x_{1,\psi}=x_{\tau_k}+(1-\tau_k)v_\psi.
 \label{eq:app-endpoint-predictions}
\end{equation}
Following the Gaussian transition construction used in Flow-OPD~\cite{fang2026flowopd}, we choose a positive auxiliary diffusion scale $\eta$ and define the time-dependent diffusion scale $g_k>0$ by
\begin{equation}
 g_k^2=\eta^2\frac{\tau_k}{1-\widetilde\tau_k},\qquad
 \widetilde\tau_k=\begin{cases}
 \tau_1,&k=0,\\
 \tau_k,&k>0.
 \end{cases}
 \label{eq:app-auxiliary-scale}
\end{equation}
Replacing the denominator's $\tau_0=1$ by $\tau_1$ keeps this expression finite at the first step.
With $I$ denoting the $m\times m$ identity matrix and $\alpha_k,\beta_k$ the endpoint coefficients, the transition used to define the loss is
\begin{equation}
 \begin{aligned}
 q_\psi^{\tau_k}&=\mathcal N(\mu_\psi^{\tau_k},\sigma_{\tau_k}^2 I),
 &\sigma_{\tau_k}^2&=\Delta g_k^2,\\
 \mu_\psi^{\tau_k}&=\alpha_k\widehat x_{0,\psi}+\beta_k\widehat x_{1,\psi},\\
 \alpha_k&=1-\tau_k+\Delta,
 &\beta_k&=\tau_k-\Delta-\frac{g_k^2\Delta}{2\tau_k}.
 \end{aligned}
 \label{eq:app-transition-coefficients}
\end{equation}
This schedule is shared by student and teacher.
Substituting \cref{eq:app-endpoint-predictions} separates the common state term from the predicted velocity:
\begin{equation}
 \begin{aligned}
 \mu_\psi^{\tau_k}&=h_{\tau_k}(x_{\tau_k})+c_{\tau_k}v_\psi,\\
 h_{\tau_k}(x)&=\left(1-\frac{g_k^2\Delta}{2\tau_k}\right)x,\\
 c_{\tau_k}&=-\Delta\left(1+\frac{(1-\tau_k)g_k^2}{2\tau_k}\right).
 \end{aligned}
 \label{eq:app-transition-mean}
\end{equation}
These coefficients instantiate \cref{eq:auxiliary-kernel} for the chosen transition schedule.

\subsection{KL Derivation and Timestep Weights}
\label{app:kl-derivation}
At the same query, $h_{\tau_k}(x_{\tau_k})$ cancels, so
$\mu_\theta^{\tau_k}-\mu_{\phi_i}^{\tau_k}=c_{\tau_k}(v_\theta-v_{\phi_i})$.
Because the two Gaussians have equal covariance, their normalizing constants also cancel.
For an auxiliary next state $x^{\prime}\sim q_\theta^{\tau_k}$,
\begin{equation}
 \begin{aligned}
 \KL(q_\theta^{\tau_k}\|q_{\phi_i}^{\tau_k})
 &=\E_{x^{\prime}}\!\left[
 \frac{\|x^{\prime}-\mu_{\phi_i}^{\tau_k}\|_2^2-\|x^{\prime}-\mu_\theta^{\tau_k}\|_2^2}
 {2\sigma_{\tau_k}^2}\right]\\
 &=\frac{\|\mu_\theta^{\tau_k}-\mu_{\phi_i}^{\tau_k}\|_2^2}{2\sigma_{\tau_k}^2}\\
 &=\frac{c_{\tau_k}^2}{2\sigma_{\tau_k}^2}\|v_\theta-v_{\phi_i}\|_2^2.
 \end{aligned}
 \label{eq:app-kl-derivation}
\end{equation}
The second equality uses $\E[x^{\prime}-\mu_\theta^{\tau_k}]=0$.
Dividing by the number of action elements $m$ gives the training loss, where MSE averages squared velocity errors over these elements and $\sg$ denotes stop-gradient:
\begin{equation}
 \ell_i=\frac{1}{m}\KL(q_\theta^{\tau_k}\|q_{\phi_i}^{\tau_k})
 =w(\tau_k)\,\operatorname{MSE}(v_\theta,\sg[v_{\phi_i}]),
 \label{eq:app-per-element-loss}
\end{equation}
The timestep weight is
\begin{equation}
 w(\tau_k)=\frac{c_{\tau_k}^2}{2\sigma_{\tau_k}^2}
 =\frac{\Delta}{2g_k^2}
 \left(1+\frac{(1-\tau_k)g_k^2}{2\tau_k}\right)^2.
 \label{eq:app-time-weights}
\end{equation}

For $k>0$, substituting $g_k^2=\eta^2\tau_k/(1-\tau_k)$ makes the time dependence explicit.
At $k=0$, the denominator substitution in \cref{eq:app-auxiliary-scale} gives $g_0^2=\eta^2/\Delta$.
Consequently,
\begin{equation}
 w(\tau_k)=\begin{cases}
 \displaystyle\frac{\Delta^2}{2\eta^2},& k=0,\\[6pt]
 \displaystyle\frac{\Delta(1+\eta^2/2)^2}{2\eta^2}
 \frac{1-\tau_k}{\tau_k},&1\leq k\leq L-1.
 \end{cases}
 \label{eq:app-explicit-time-weights}
\end{equation}
For $k>0$, the weights are proportional to $(1-\tau_k)/\tau_k$, emphasizing velocity agreement closer to the action endpoint.
We sample flow indices uniformly and apply these weights without renormalizing them across timesteps.
They are separate from the task-group coefficients $b_i/B$ in \cref{eq:sync}, which arise from query counts.

The loss is evaluated analytically at fixed queries, with gradients only through the student velocity prediction.
The resulting KL compares the transitions defined above at the sampled states, not the complete policies.

\subsection{Use with ODE Sampling}
\label{app:ode-sampling}
Rollout and flow refresh use ODE sampling from Gaussian noise. Let $F_\psi^k(x,o)$ denote one Euler step from state $x$ at time $\tau_k$:
\begin{equation}
 F_\psi^k(x,o)=x-\Delta v_\psi(x,\tau_k\mid o).
 \label{eq:ode-step}
\end{equation}
At $x=x_{\tau_k}$ and the same observation $o$, the student and teacher updates differ by
\begin{equation}
 \|F_\theta^k(x,o)-F_{\phi_i}^k(x,o)\|_2^2
 =\Delta^2\|v_\theta-v_{\phi_i}\|_2^2.
 \label{eq:ode-matching}
\end{equation}
Thus the loss also matches ODE updates at the sampled states~\cite{li2026diffusionopd}.
The Gaussian variance defines the loss without adding noise to these updates.

\subsection{Action Normalization and Flow Time}
\label{app:action-coordinates}
Student and teacher velocities must use the same action coordinates.
The $\pi_{0.5}$ checkpoints on RoboTwin 2.0 share task-conditioned normalization; GR00T N1.5 checkpoints on LIBERO can have different statistics, requiring conversion before computing the loss.

The decreasing time $\tau$ matches $\pi_{0.5}$; GR00T N1.5 uses increasing time $s=1-\tau$, with $v_\tau(x,\tau)=-v_s(x,1-\tau)$.

Let $z_\tau$ and $y_\tau$ denote flow states in teacher and student coordinates, respectively.
At the action endpoint, their normalization statistics give $y_0=Az_0+b$, where $A$ is a diagonal matrix with positive entries and $b$ is a shift vector.
We interpolate this conversion from the identity at the noise endpoint:
\begin{equation}
 M_\tau=\tau I+(1-\tau)A,\qquad
 y_\tau=M_\tau z_\tau+(1-\tau)b.
 \label{eq:app-coordinate-map}
\end{equation}
This choice preserves common noise coordinates at $\tau=1$ and recovers the action conversion at $\tau=0$.
Differentiating gives the corresponding velocity conversion:
\begin{equation}
 \frac{dy_\tau}{d\tau}
 =M_\tau\frac{dz_\tau}{d\tau}+(I-A)z_\tau-b.
 \label{eq:app-velocity-map}
\end{equation}
Given a student state $y_\tau$, we query the teacher at $z_\tau=M_\tau^{-1}(y_\tau-(1-\tau)b)$ and transform its predicted velocity using \cref{eq:app-velocity-map}.
After this velocity conversion, we define both auxiliary Gaussian transitions in student coordinates with the shared covariance above.

\section{Experimental Setup and Implementation Details}
\label{app:robotwin-details}
\label{app:training-details}
Our implementation builds on RLinf~\cite{yu2025rlinf,zang2026rlinfvla}.

\subsection{Models and Initialization}
\label{app:checkpoint-sources}
\paragraph{RoboTwin 2.0 + {\boldmath$\pi_{0.5}$}.}
The four groups are Open laptop, Handover mic, Dump bin, and Stack two bowls, each with a task-specific SFT specialist.
We use the released specialists from PACE~\cite{nie2026pace} (\href{https://huggingface.co/niejunnan25/pi05-robotwin}{\nolinkurl{niejunnan25/pi05-robotwin}}).
The shared student is initialized by 400 joint SFT updates on 45 demonstrations per task (180 total).
Online distillation updates the full $\pi_{0.5}$ policy, including the vision-language backbone and action expert.

\paragraph{LIBERO + GR00T N1.5.}
Spatial, Object, Goal, and Long each form one group of ten tasks.
The four suite-specific PPO specialists are released by RLinf~\cite{zang2026rlinfvla}:
\href{https://huggingface.co/RLinf/RLinf-Gr00t-RL-Spatial-Step400}{Spatial (step 400)},
\href{https://huggingface.co/RLinf/RLinf-Gr00t-RL-Object-Step400}{Object (step 400)},
\href{https://huggingface.co/RLinf/RLinf-Gr00t-RL-Goal-Step500}{Goal (step 500)}, and
\href{https://huggingface.co/RLinf/RLinf-Gr00t-RL-Long-Step300}{Long (step 300)}.
The student starts from the public few-shot joint SFT checkpoint \href{https://huggingface.co/RLobot-jun/gr00t-n1.5-libero-fewshot-combined-1k}{\nolinkurl{RLobot-jun/gr00t-n1.5-libero-fewshot-combined-1k}}, followed by 50 offline distillation updates with these specialists and the analytic KL loss.
The fixed observation pool contains 196 successful teacher trajectories from 277 collection attempts; flow queries are regenerated under the student during offline training.
This preparation uses global batch 512, learning rate $3\times10^{-5}$, and ten warmup updates.
The vision and language backbones remain frozen during online training; differences in checkpoint normalization are handled as described in Appendix~\ref{app:loss}.

All compared online methods within a benchmark start from the same initialized student with fresh optimizer states and the same frozen specialists.
Initialization costs are separate from the online interaction budget and shared across these comparisons.

\subsection{Training Configuration}
\label{app:training-configuration}
\Cref{tab:training-configuration} lists the settings used for the main comparisons.
We cross uniform versus adaptive allocation with $R\in\{1,2\}$, using two training seeds per method.
The trajectory budget $T$ per round and query batch size $B$ per student update stay fixed.
Thus $R=2$ uses twice as many student updates and supervised queries as $R=1$ at the same collected-trajectory budget.
Environment-step counts can differ because tasks have different durations.

\begin{table}[t]
\centering\footnotesize\setlength{\tabcolsep}{3pt}
\caption{Training settings. Prediction and execution lengths count action steps; the loss dimensions are action steps $\times$ coordinates. LIBERO execution prefixes follow the suite order Spatial, Object, Goal, Long.}
\label{tab:training-configuration}
\begin{tabular}{lcc}
\toprule
Setting & \shortstack{RoboTwin 2.0\\+ $\pi_{0.5}$} & \shortstack{LIBERO\\+ GR00T N1.5} \\
\midrule
Trajectories per round $T$ & 32 & 64 \\
Queries per update $B$ & 256 & 512 \\
Learning rate & $10^{-5}$ & $3\times10^{-5}$ \\
Weight decay & $10^{-5}$ & 0 \\
Optimizer warmup (updates) & 4 & 4 \\
Save interval (rounds) & 5 & 10 \\
ODE steps $L$ & 10 & 4 \\
Auxiliary scale $\eta$ & 0.5 & 0.3 \\
Prediction horizon & 50 & 16 \\
Action chunk in loss & $50\times32$ & $10\times7$ \\
Executed action prefix & 25 & 5 / 5 / 5 / 10 \\
\bottomrule
\end{tabular}
\end{table}
The learning rate is constant after warmup, which is counted in student updates.
Both configurations use optimizer coefficients $(\beta_1,\beta_2)=(0.9,0.95)$, numerical epsilon $10^{-8}$, and gradient clipping at norm 1.
Within each configuration, optimizer settings, trainable parameters, and the ODE sampler remain fixed across methods.

\paragraph{Allocation settings.}
\label{app:allocation-implementation}
Adaptive runs begin with uniform collection and then estimate each group's success from a moving window of training rollouts.
Let $n_z^{(r)}$ and $s_z^{(r)}$ denote the episode and success counts for task $z$ in the window preceding round $r$.
Group success averages tasks equally:
\begin{equation}
 \widehat S_i^{(r)}
 =\frac{1}{|\mathcal G_i|}\sum_{z\in\mathcal G_i}
 \frac{s_z^{(r)}}{n_z^{(r)}}.
 \label{eq:student-success}
\end{equation}
These estimates enter the squared positive-gap rule in \cref{eq:allocation}.
All-zero gaps give uniform priorities.
\Cref{tab:allocation-settings} lists the coverage and quota constraints; these settings are identical across reuse factors.
If any task lacks the required window episodes, the previous quotas remain in use until a valid scheduled decision.

\begin{table}[t]
\centering\footnotesize\setlength{\tabcolsep}{3pt}
\caption{Adaptive allocation settings. Episode thresholds apply to each task in the success-estimation window; quota limits apply to each group.}
\label{tab:allocation-settings}
\begin{tabular}{lcc}
\toprule
Setting & \shortstack{RoboTwin 2.0\\+ $\pi_{0.5}$} & \shortstack{LIBERO\\+ GR00T N1.5} \\
\midrule
Uniform warmup (rounds) & 10 & 10 \\
Success window (rounds) & 10 & 10 \\
Decision interval (rounds) & 5 & 5 \\
Minimum window episodes/task & 40 & 1 \\
Minimum trajectories/group & 4 & 4 \\
Teacher reference episodes/task & 20 & 20 \\
\bottomrule
\end{tabular}
\end{table}
Fixed teacher references are estimated before training, averaging tasks equally within each group.
For RoboTwin 2.0, this calibration is separate from the held-out specialist evaluation reported in the paper.
For LIBERO, the standalone teacher evaluations also supply the reported specialist references.
Student checkpoint evaluations never enter the allocator.

\paragraph{Integer quotas and query sampling.}
We convert the desired shares $p_i$ into integer rollout quotas within per-group lower and upper bounds, while preserving $\sum_i q_i=T$.
Each group receives at least four trajectories per round to maintain coverage; the remaining budget is assigned to approximate the desired shares within these bounds.
Query counts follow the realized shares $q_i/T$ and are rounded to integers with $\sum_i b_i=B$.
The resulting batch composition determines each group's loss coefficient, as in \cref{eq:sync}.

Within each group, observations are sampled uniformly from the retained pool, with replacement when needed.
Longer episodes can contribute more observations; equal-task averaging applies to success estimation, not to individual training queries.
Quotas and query counts stay fixed during a round's $R$ updates, while observation batches are resampled from the full pool.
Flow refresh follows \cref{sec:reuse}, and the next collection round replaces the pool.

\newpage
\subsection{Independent Evaluation}
\label{app:evaluation-protocol}
All main results use independent evaluations of saved checkpoints, rather than training-rollout success.
Metrics are computed within each training seed before averaging; curve bands report sample standard deviations across the two seeds.

\paragraph{RoboTwin 2.0 + {\boldmath$\pi_{0.5}$}.}
Each checkpoint is evaluated on the same fixed pool of 100 scenes and instructions per task, with episode-specific random seeds.
The horizons for Open laptop, Handover mic, Dump bin, and Stack two bowls are 700, 600, 600, and 900 control steps, respectively.
The evaluator uses the same action normalization, ODE steps, and execution prefix as training.
Reported curves include initialization and checkpoints every five rounds through round 40; the endpoint table uses round 40.
The initialized student and routed specialists use the same independent evaluation protocol.

\paragraph{LIBERO + GR00T N1.5.}
Spatial, Object, Goal, and Long use horizons of 240, 240, 320, and 480 control steps, respectively.
Evaluation uses the execution prefixes listed in \cref{tab:training-configuration}.
Learning curves use 20 episodes per task at rounds 0, 10, 20, 30, 40, 60, and 80; endpoint tables use 50 episodes per task at round 80.
The initialized student has a shared 50-episode-per-task reference for the endpoint table.

\onecolumn
\raggedbottom
\section{Additional Experimental Results}
\label{app:additional-results}
We examine which task groups benefit and how allocation responds during learning.
In the figure legends, Uniform and Adaptive denote the allocation strategy; $R$ is the number of student updates per rollout round.
Standard MOPD uses uniform allocation with $R=1$, while RoboMOPD uses adaptive allocation with $R=2$.
Adaptive allocation adjusts both rollout quotas and query shares.

\subsection{Additional Loss Curves}
\label{app:rollout-budget}
\begin{supplementpanel}[8pt]
\includegraphics[width=0.9\textwidth]{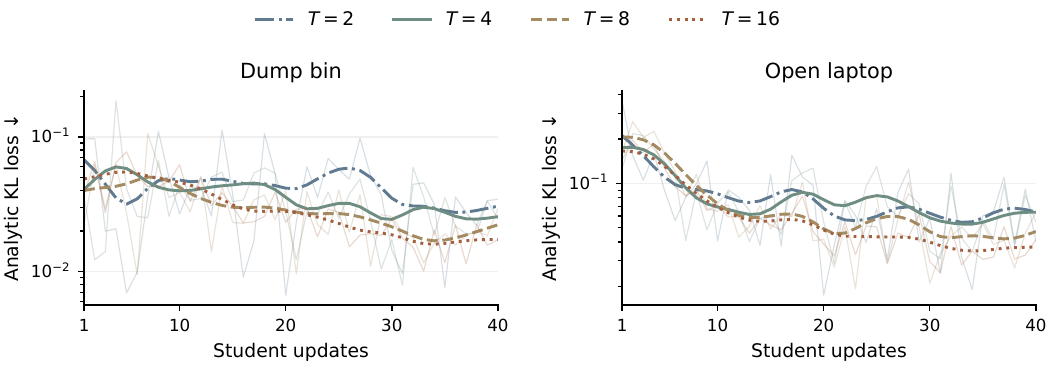}
\caption{\textbf{Additional loss curves for \cref{fig:rollout-budget}.} All four trajectory budgets ($T=2,4,8,16$) over the same update interval (1--40) as the main figure. The loss axes are logarithmic. Thin lines show raw losses; thick lines use Gaussian smoothing ($\sigma=2$ updates), computed only within the displayed interval. Each task--budget setting has one training run.}
\label{fig:rollout-budget-interactions}
\end{supplementpanel}
The runs use $\pi_{0.5}$ with one frozen specialist per task, $B=256$, $R=1$, and learning rate $10^{-5}$ after four warmup updates; only $T$ varies.
Loss is measured on each run's student-visited observations and flow states, with its ordering across budgets varying by task and update.
With $R=1$, each update follows one rollout round.

\subsection{Learning-Curve Metrics}
\label{app:learning-curve-metrics}
Interval averages use trapezoidal integration over the stated rollout rounds, divided by the interval length. We integrate unsmoothed checkpoint metrics within each seed before averaging; this accounts for unequal evaluation spacing and retains the original metric units.

\Needspace{0.45\textheight}
\subsection{Complete Learning Curves and Task-Group Results}
\label{app:all-configurations}
\label{app:robotwin-results}
\label{app:libero-results}
\begin{supplementpanel}[3pt]
\includegraphics[width=\textwidth]{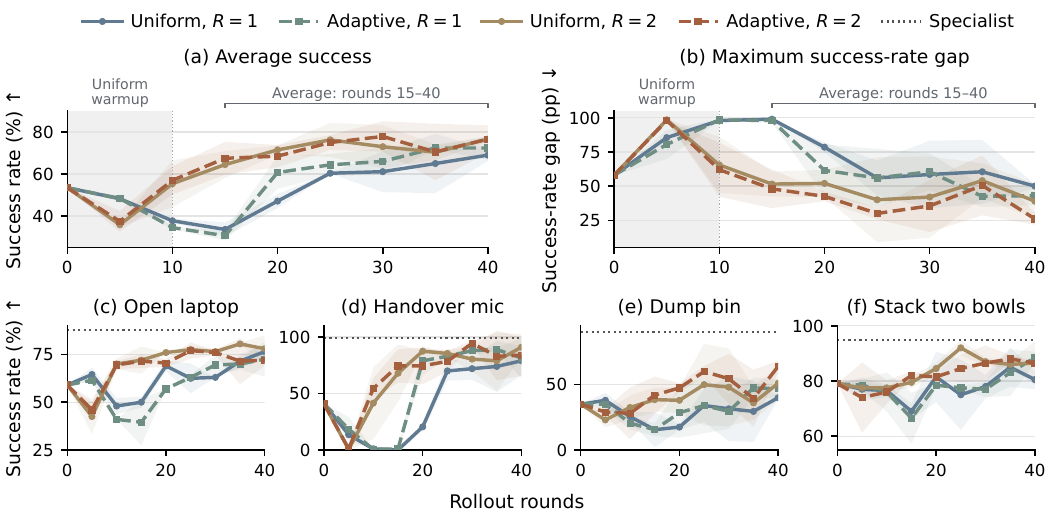}
\caption{\textbf{RoboTwin 2.0: complete component comparison.} (a,b) Average success and maximum success-rate gap; (c--f) success by task. Lines show unsmoothed two-seed means; bands show sample SD. Horizontal dotted lines in (c--f) denote specialist success rates. Grey shading marks uniform warmup; brackets mark the main averaging interval.}
\label{fig:learning}
\label{fig:robotwin-tasks}
\end{supplementpanel}
\begin{supplementpanel}
\includegraphics[width=\textwidth]{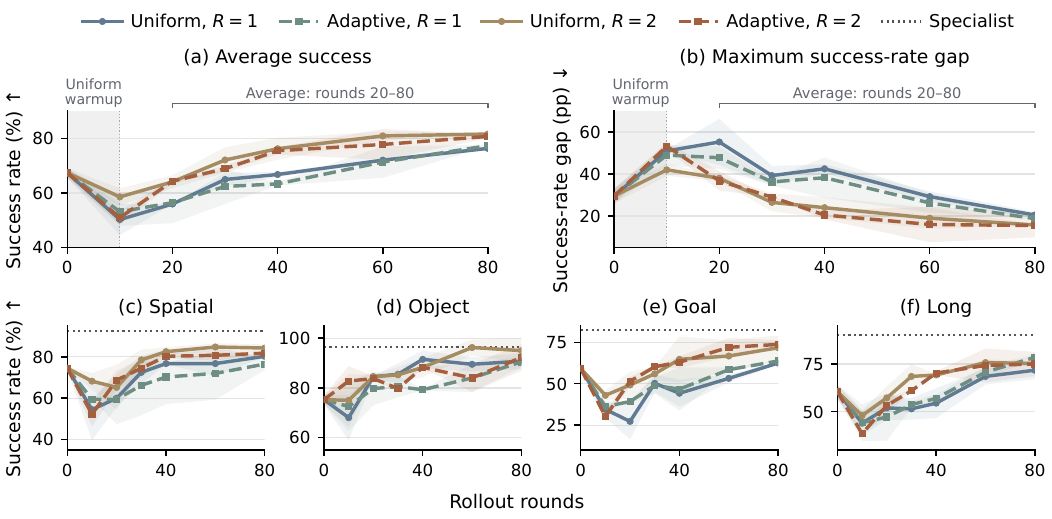}
\caption{\textbf{LIBERO: complete component comparison.} (a,b) Average success and maximum success-rate gap; (c--f) success by suite, averaging its ten tasks. Lines, bands, and annotations follow \cref{fig:learning}. Both figures use the evaluation protocol in Appendix~\ref{app:training-details}.}
\label{fig:libero-learning}
\label{fig:libero-suites}
\end{supplementpanel}

At $R=2$, adaptive allocation improves interval-averaged success on Dump bin, the limiting task under uniform allocation on RoboTwin in both seeds.
On LIBERO, Goal improves while Spatial and Object decline; Long accounts for most of the largest suite gaps.
Including round 0 in both benchmarks preserves RoboMOPD's advantage over Standard MOPD in average success and average maximum gap.

\Needspace{0.85\textheight}
\subsection{Allocation during Learning}
\label{app:allocation-dynamics}
For RoboMOPD ($R=2$), we compare rollout shares with gaps estimated from training rollouts and gaps measured by independent evaluation.
Both RoboTwin seeds are shown separately; LIBERO seed 1 provides a single-run case study.
Training feedback averages recent rollout outcomes, whereas independent evaluation measures a saved checkpoint.

\begin{supplementpanel}
\centering
\includegraphics[width=\textwidth]{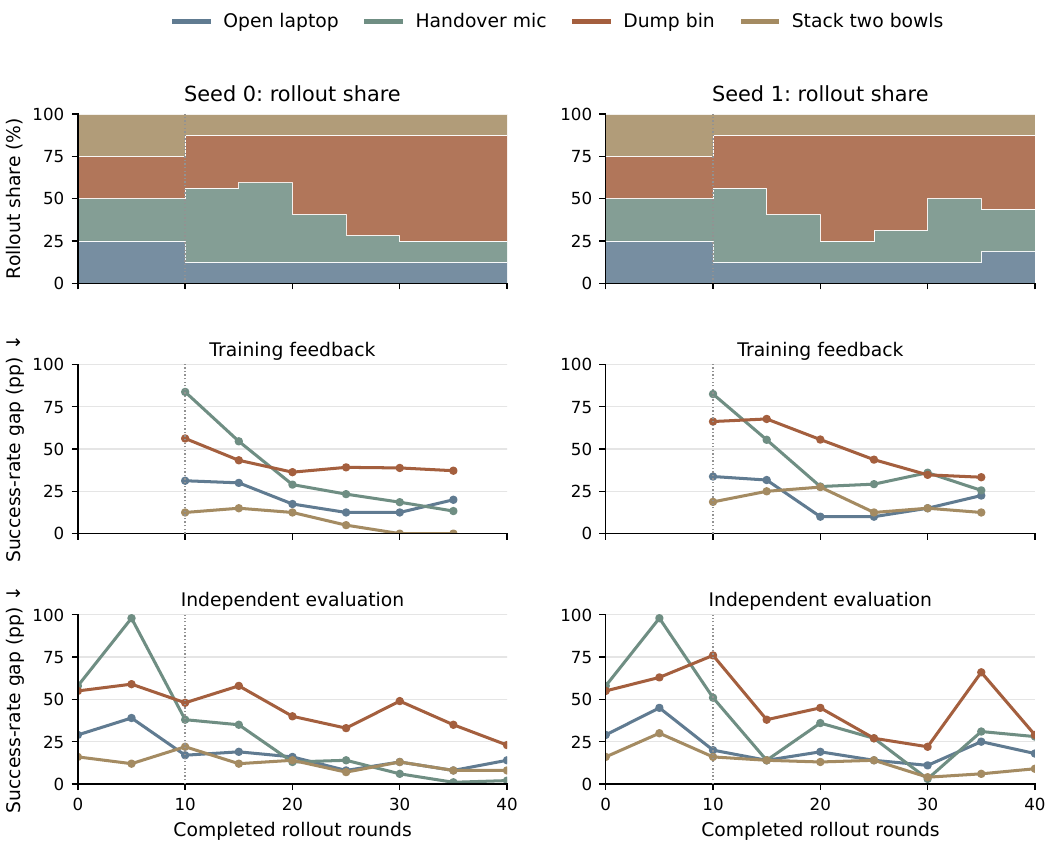}
\caption{\textbf{Allocation dynamics on RoboTwin 2.0.} Each column is one run. Top: each task's share of 32 trajectories per round. Middle: positive teacher--student gaps estimated from the preceding ten training rounds, at allocation decisions. Bottom: gaps from independent evaluation. The vertical dotted line marks the end of uniform warmup. Feedback at completed round $r$ controls collection for round $r+1$. Training gaps use calibration references and evaluation gaps use held-out specialist scores (Appendix~\ref{app:training-details}). Traces are unsmoothed individual runs.}
\label{fig:allocation-dynamics-robotwin}
\end{supplementpanel}
\paragraph{RoboTwin 2.0.}
Both seeds first assign Handover mic 14 of 32 trajectories in response to its largest training gap, then shift toward Dump bin as the former improves (\cref{fig:allocation-dynamics-robotwin}).
Across rounds 11--40, Dump bin receives 48.4\% and 46.4\% of trajectories in the two seeds, compared with 25\% under uniform allocation.
Over rounds 15--40, independent evaluations show average success gains of 8.1 and 7.0~pp over uniform allocation with $R=2$ on this task.
The quotas remain responsive: seed 1 temporarily shifts budget back to Handover mic when its relative gap grows.

\begin{supplementpanel}
\centering
\includegraphics[width=\textwidth]{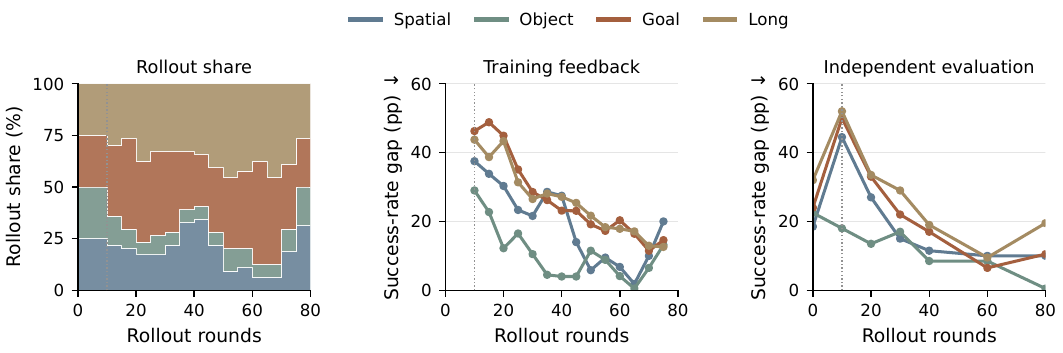}
\caption{\textbf{Allocation dynamics on LIBERO, seed 1.} Left: suite shares of 64 trajectories per round. Middle: training feedback gaps. Right: suite gaps from independent evaluation. Definitions follow \cref{fig:allocation-dynamics-robotwin}; training and evaluation use the same teacher references.}
\label{fig:allocation-dynamics-libero}
\end{supplementpanel}
\paragraph{LIBERO.}
Goal and Long receive 35.7\% and 35.9\% of post-warmup trajectories, while Object receives 9.0\% as its training gap becomes small (\cref{fig:allocation-dynamics-libero}).
Spatial regains budget when its estimated gap increases late in training.
Goal and Long improve in independent evaluations, but Long retains the largest final suite gap.
Thus the allocator responds to lagging groups without ensuring that they catch up equally quickly.
\Needspace{0.48\textheight}
\section{Sensitivity to Rollout Reuse}
\label{app:sensitivity}
\label{app:reuse-factor}
We vary $R\in\{1,2,4\}$ while keeping adaptive allocation enabled.
Within each benchmark, the trajectory budget per round, query batch per update, and learning-rate schedule remain fixed.
Larger $R$ therefore increases updates at the same collected-trajectory budget.

\begin{supplementpanel}
\centering
\includegraphics[width=\textwidth]{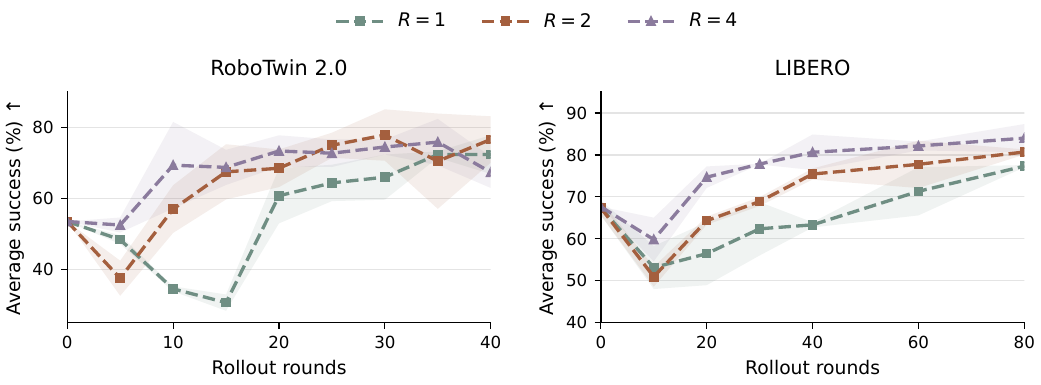}
\caption{\textbf{Sensitivity to the reuse factor in RoboMOPD.} Average success with adaptive allocation on RoboTwin 2.0 and LIBERO. Lines are unsmoothed two-seed means; bands show sample SD. Each round collects 32 and 64 trajectories, respectively; evaluation uses 100 and 20 episodes/task. LIBERO $R=4$ uses a fresh evaluation of the same initializer at round 0, shared across its two runs.}
\label{fig:adaptive-reuse-sensitivity}
\end{supplementpanel}
Increasing $R$ from 1 to 2 improves interval-averaged success on both benchmarks, but further reuse has different effects (\cref{fig:adaptive-reuse-sensitivity}).
On RoboTwin, $R=4$ reaches higher success earlier without sustaining an advantage: over rounds 15--40, $R=4$ and $R=2$ average 72.91\% and 72.79\%.
On LIBERO, $R=4$ raises interval-averaged success from 75.06\% to 80.72\% over rounds 20--80.
We use $R=2$ as the common default.

\clearpage
\section{Qualitative Case Studies}
\label{app:qualitative-cases}
We examine capability coverage, changes in execution, and remaining gaps through matched scenes and instructions.
Within each benchmark, every example uses one fixed RoboMOPD checkpoint without querying teachers at inference: seed 1 at round 50 for RoboTwin 2.0 and seed 1 at round 80 for LIBERO.
Success labels follow each benchmark's task criteria.

\subsection{Capabilities across Task Groups}
\begin{supplementpanel}
\includegraphics[width=\textwidth]{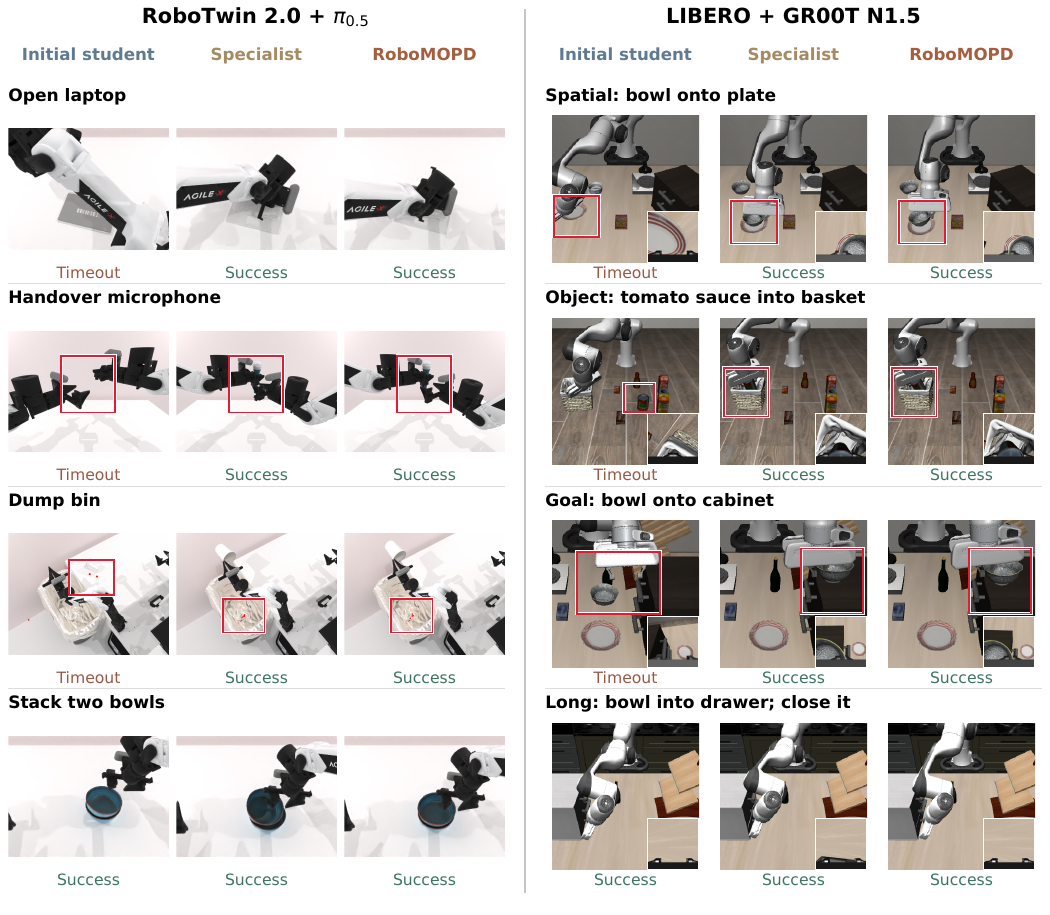}
\caption{\textbf{Four specialist groups represented in one student per benchmark.} Each task row shows matched terminal observations from the initializer, its corresponding specialist, and the same RoboMOPD student. The first three rows in each benchmark illustrate new successes; the bottom row illustrates a retained success. Red boxes highlight where the bin contents land, the microphone handover region, and where objects end up in the Spatial, Object, and Goal tasks. Handover uses a fixed external observer view; LIBERO includes wrist-camera insets, and Dump bin uses the external camera described in \cref{fig:qualitative-execution}.}
\label{fig:qualitative-coverage}
\end{supplementpanel}
\paragraph{The student acquires task-specific skills while retaining existing capabilities.}
Across both benchmarks, the examples illustrate how skills from different specialists are incorporated into a single policy (\cref{fig:qualitative-coverage}).
Newly successful executions complement retained successes in bowl stacking and the drawer sequence.
The failure cases below reveal where consolidation remains incomplete.

\clearpage
\subsection{Changes in Task Execution}
\begin{supplementpanel}
\includegraphics[width=0.96\textwidth]{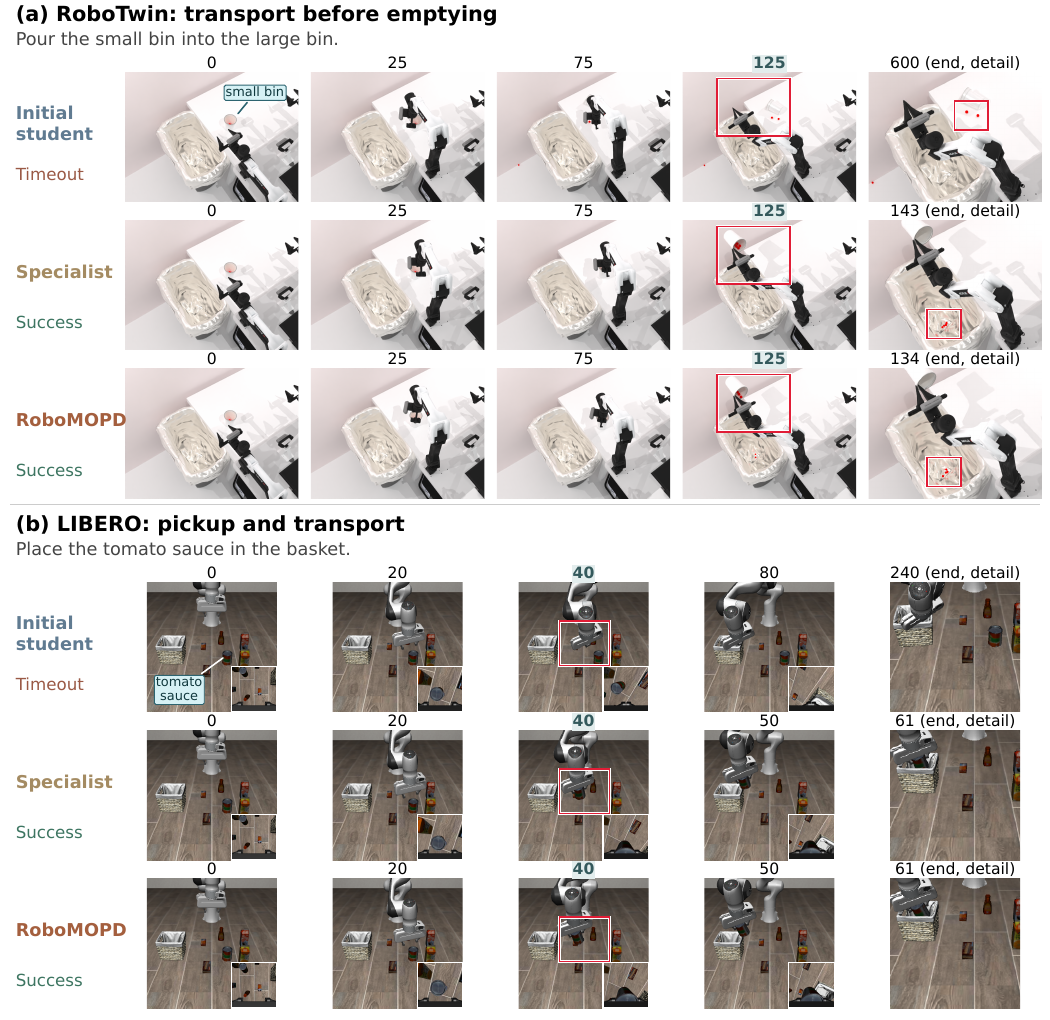}
\caption{\textbf{Successful acquisition on two benchmarks.} Red boxes mark the regions to compare across policies. (a) RoboTwin Dump bin, episode 2. Compare the small bin with the receiving rim at step 125, then look where the contents landed. (b) LIBERO Object task 15, initial state 0. Compare the gripper and sauce can at step 40. The final column enlarges the same region across policies at their respective termination steps. Dump bin uses an external camera. LIBERO includes wrist views before termination.}
\label{fig:qualitative-execution}
\end{supplementpanel}
\paragraph{A useful motion must occur in the right task state.}
The initialization already tips the bin in \cref{fig:qualitative-execution}(a), but spills its contents on the table.
RoboMOPD first transports it over the receptacle, then empties it.
The gain concerns the order and location of manipulation, rather than merely producing a tipping motion.

\paragraph{Object outcomes distinguish progress from arm motion.}
In \cref{fig:qualitative-execution}(b), the initializer leaves the target outside the basket, while RoboMOPD carries it inside.
Both cases connect success-rate gains to completing the requested change in object arrangement.
Reaching the target region or producing part of the motion is insufficient; the student must carry the manipulation through to its goal.

\clearpage
\subsection{Remaining Failure Cases}
\begin{supplementpanel}
\includegraphics[width=0.94\textwidth]{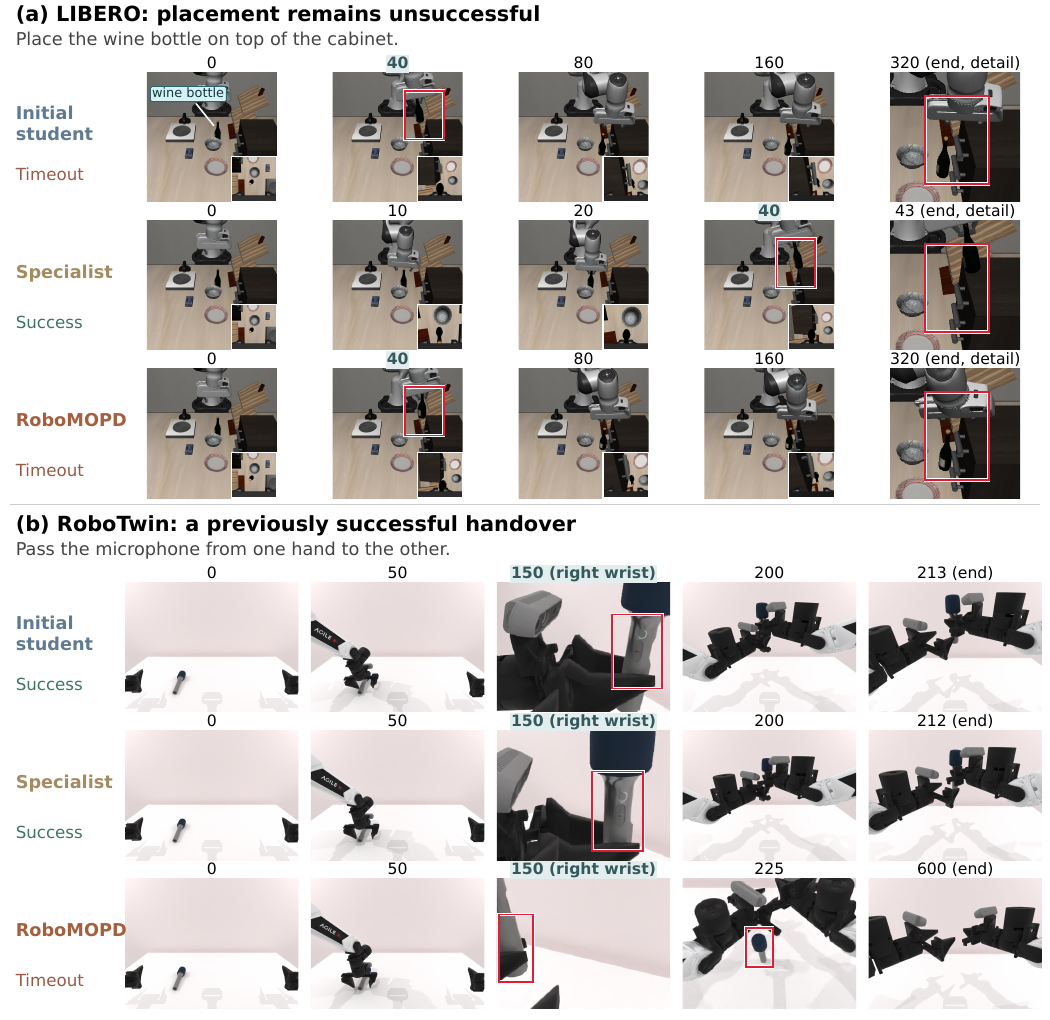}
\caption{\textbf{Two distinct failure patterns.} (a) LIBERO Goal task 22, state 0. Red boxes highlight the bottle relative to the cabinet edge at step 40 and at termination. (b) RoboTwin Handover microphone, episode 11. At step 150, the boxes mark the microphone handle in all three right-wrist views, and at step 225, a box highlights the microphone below both grippers in the RoboMOPD rollout. The final column shows matched terminal crops in (a) and matched terminal views in (b). LIBERO views follow \cref{fig:qualitative-execution}.}
\label{fig:qualitative-failures}
\end{supplementpanel}
\paragraph{Group coverage can hide task-specific gaps.}
RoboMOPD succeeds at Goal-suite bowl placement in \cref{fig:qualitative-coverage}, yet fails at the wine-bottle placement in \cref{fig:qualitative-failures}(a), which the specialist completes.
Moving the bottle is insufficient for the terminal goal.
Thus a suite can contain both successful executions and unresolved failures; its average success cannot locate the remaining gaps.

\paragraph{Acquisition and retention are separate outcomes.}
The handover case in \cref{fig:qualitative-failures}(b) differs: the initializer succeeds, but RoboMOPD fails on the same scene.
RoboMOPD succeeds on another handover scene in \cref{fig:qualitative-coverage}, so this is scene-specific regression rather than complete loss of the task.
These cases distinguish incomplete skill acquisition from failures to retain previously successful behavior.

\end{document}